\documentclass[11pt]{article}
\usepackage{authblk}
\usepackage{amsfonts}
\usepackage[table]{xcolor}
\usepackage{graphicx} 
\usepackage{natbib}
\usepackage{tikz}
\usetikzlibrary{graphs}
\usepackage{hyperref}

\usepackage{csquotes}

\usepackage{amsmath,amsthm,amssymb}
\usepackage{a4wide}
\usepackage{dsfont}
\usepackage{todonotes}
\usepackage{url}
\usepackage{enumitem}
\usepackage{placeins}
\usepackage{float}
\usepackage{mathrsfs}
\usepackage{algorithm}
\usepackage{algpseudocode}
\usepackage{wrapfig}
\usepackage{pdflscape} 
\usepackage{algpseudocode}
\usepackage[margin=1in]{geometry}
\usepackage{caption}
\usepackage{makecell}
\usepackage{geometry}
\usepackage{pdflscape}
\usepackage{longtable}
\usepackage{multirow}

\newcounter{algmain}
\newcounter{algsub}

\renewcommand{\thealgorithm}{%
  \arabic{algmain}\alph{algsub}%
}

\newcommand{\setalgnum}[2]{%
  \setcounter{algmain}{#1}%
  \setcounter{algsub}{#2}%
}

\usepackage{amsthm}

\newtheorem{theoreminner}{Theorem}
\newtheorem{corollaryinner}{Corollary}

\newenvironment{theorem}[2]
  {\begin{theoreminner}[#1]\label{thm:#2}}
  {\end{theoreminner}}

\newenvironment{corollary}[2]
  {\begin{corollaryinner}[#1]\label{cor:#2}}
  {\end{corollaryinner}}

\newcommand{\N}{\mathbb{N}}
\newcommand{\I}{\mathbb{I}}
\newcommand{\R}{\mathbb{R}}
\newcommand{\E}{\mathbb{E}}

\newcommand{\Prob}{\mathbb{P}}
\newcommand{\argmax}{\mathop{\mathrm{arg\,max}}}
\newcommand{\argmin}{\mathop{\mathrm{arg\,min}}}

\newcommand{\Var}{\textnormal{Var}}

\def\multiset#1#2{\ensuremath{\left(\kern-.3em\left(\genfrac{}{}{0pt}{}{#1}{#2}\right)\kern-.3em\right)}}

\def\keywords{\vspace{.5em}
{\textit{Keywords}:\,\relax%
}}
\def\endkeywords{\par}

\title{Distance based feature selection for  microRNA-cancer classification}
\author[1]{A. Marjanovic}
\author[1]{A. Betken}
\author[2]{C. G. M. Groothuis-Oudshoorn}
\author[3]{J. de Rooij}
\author[1]{K. Proksch}

\affil[1]{EEMCS, University of Twente, Drienerlolaan 5, 
7522 NB Enschede, Netherlands}

\affil[2]{Health Technology and Services Research, BMS, 
University of Twente, Drienerlolaan 5, 
7522 NB Enschede, Netherlands}

\affil[3]{You2Yourself B.V., Colosseum 65, 
7521 PP Enschede, Netherlands}

\date{}

\begin{document}

\maketitle

\begin{abstract}
MicroRNA (miRNA) expression profiles are of interest as potential cancer biomarkers, but the large number of measured miRNAs and the need to consider combinations of features make informative panel selection challenging. We develop a geometry-driven feature selection framework that can be used to find subsets of miRNAs with significant distributional differences between groups in case/control studies. The method maximizes separation in the original feature space by comparing within-class and between-class interpoint distance distributions. We score candidate miRNA subsets using either probability-based comparisons of interpoint distances or the overlap of their distance distributions, combined with greedy bottom-up and top-down searches. We benchmark the approach on 11 independent tissue-derived GEO tumor–control studies spanning multiple tissues and tumor types. Across datasets, the stabilized bottom-up procedure typically returns small panels (often ~4-20 miRNAs) while achieving mean AUC comparable to differential expression and standard selectors (ReliefF, mRMR, LASSO, ElasticNet). The comparison of search strategies showed that the top-down variant tends to retain larger panels, while the stabilized bottom-up procedure more consistently preserves competitive classification performance with substantially fewer selected miRNAs. A literature-based inspection of panels from colorectal and lung cancer datasets identifies selected miRNAs previously investigated in cancer-related studies. The study demonstrates that distance-distribution objectives can yield concise, interpretable miRNA signatures with competitive predictive performance across diverse cancer/control datasets.

\end{abstract}

\section{Introduction}
\noindent
MicroRNAs (miRNA) are short strands, $20$ to $25$ nucleotides, of non-coding RNA molecules that play a significant role in regulation of gene expression in many species, from algae, over animals, to humans \cite{ambros2001micrornas, griffiths2007mirbase}. Approximately $2000$ different miRNAs have been discovered in humans to date. They have several modalities of action for targeting messenger RNA (mRNA) and inducing their degradation or translational repression \cite{bartel2004micrornas}. miRNAs are implicated as a part of processes in a cell, including cell growth, differentiation, proliferation, and death. Interestingly, since their first discovery some $30$ years ago, many studies have established associations between miRNA and various pathologies in the human organism. These include different types of cancers \cite{Hausler10,UED10,WAN10}, glaucoma \cite{Hindle19}, cardio-vascular diseases such as atrial fibrillation \cite{shen2020microrna}, coronary artery disease \cite{fichtlscherer2010circulating} and heart failure \cite{fukushima2011assessment}, furthermore multiple sclerosis \cite{ma2014expression}, Alzheimer's \cite{Guo17}, Parkinson's \cite{CAGGIU20181}, infections \cite{eulalio2012mammalian} etc. In fact, miRNA are implied in most of the diseases in the WHO list of leading death causes globally \cite{mathers2009global}. Furthermore, since their initial detection in related tissues and points of origin, their presence and overall concentration stability in bodily fluids, e.g. blood serum, saliva and urine, has been established, suggesting their potential as biomarkers for general health-monitoring which can be measured non-invasively, particularly in the early detection of diseases. An overview is given in \cite{de2011analytical}.\\
Initial case-control studies empirically established disease associations by means of differential expression analysis (i.e. local tests over singular features for the case-control problem with some multiplicity correction), while subsequent research proposed causal mechanisms. Singular miRNAs as biomarkers proved to be unreliable, since a given messenger-RNA interaction can have concurring multiple miRNA dependencies (e.g. cancer expression, \cite{calin2006microrna}). The interest has therefore been moved away from singular miRNAs and shifted towards searching for panels (signatures, groups) of miRNAs which jointly classify biological states. Accumulation and aggregation of related data into large, publicly accessible databases, such as NCI Genomic Data Commons, Gene Expression Omnibus and The Cancer Genome Atlas, sparked the  interest of the machine learning community in inference based on miRNA measurements. \\

Diverse machine learning methods for disease classification have been tried recently. Paul and Maji developed rough sets based algorithm for differential expression and trained support vector machine classifiers based on the differentially expressed miRNAs selected by this algorithm on lung, pancreatic tumor and multiple sclerosis datasets \cite{paul2012rough}. He et al. compared support vector machine and random forests in osteosarcoma recurrence detection \cite{he2018support}. Rehman et al. compared panel selection and ranking of importance of miRNAs in panels based on information gain, $\chi^2$-feature selection and LASSO and trained classifiers for breast cancer using random forest and support vector machines \cite{rehman2019validation}. Wang et al. developed a support vector machine model for lung cancer detection \cite{wang2019diagnostic}. Zhao et al. used random forests to devise a panel and a classifier for Alzheimer's disease \cite{zhao2020machine}. Kamkar et al. applied a network biology approach to define co-expression modules of circulating miRNAs and trained multiple classifiers, including logistic regression and random forests, achieving high accuracy in multi-cancer and gastric cancer detection tasks \cite{kamkar2025circulating}. \\ 

Larger datasets have facilitated further studies in multiclass classification and joint panel search.  Piao et al. tested an ensemble classifier with feature selection method in multiclass cancer classification based on the estimation of miRNA relevance based on information gain \cite{piao2017multiclass}.  Cancer classification of $28$ different cancer types over a panel of $100$ miRNA using ensemble classifier has been studied by Lopez-Ricon et al. \cite{lopez2019automatic}. Laplante and Akhloufi have utilized a deep learning approach in cancer classification \cite{laplante2020predicting}. Acs et al. studied the stability of miRNA panels in an increasing number of cancer classes, using support vector machines and random forest classifiers \cite{acs2023exploration}. Such studies demonstrate the feasibility of miRNA-based classification using a variety of machine learning approaches, while also illustrating the importance of feature selection for constructing predictive miRNA panels. However, they do not establish which feature selection principles are most suitable for obtaining compact panels with competitive predictive performance across different cancer datasets. In particular, the use of differences between within-class and between-class interpoint-distance distributions as a criterion for selecting miRNA panels has received comparatively little attention. This provides the motivation for investigating distance-distribution-based feature selection and benchmarking it against established approaches.  \\

One major challenge in both binary and multiclass classification based on miRNA measurements consists in their high dimensionality and relatively low sample sizes, and therefore some form of dimensionality reduction or feature selection is needed. The empirical investigation in this article focuses on binary cancer-control classification. Popular choices include principal component analysis and feature selection based on mutual information and information gain. Principal component analysis identifies directions of large variance rather than subsets of the original miRNAs, while commonly used univariate information-based filters assess the relevance of individual features and may overlook their joint contribution to class separation. In this article we propose feature selection algorithms relying on the geometry of the underlying feature spaces and examine their performance. The algorithms select feature subspaces that maximize differences between the interpoint-distance distributions of the point clouds. It has been demonstrated (c.f. for example \cite{acs2023exploration}) that a support vector machine with a plain linear kernel separates groups for a well-chosen panel, suggesting that the geometry of the corresponding feature spaces contains information that can be exploited for classification. Furthermore, in contrast to PCA, the proposed methods retain the original miRNAs rather than constructing new features, thereby facilitating the biological interpretation of the selected panels. \\

 Unlike classical differential expression methods, which evaluate features independently, our method selects panels by maximizing the geometric separation between classes in the original feature space. The geometric selection criterion operates on subsets of the original miRNA features, without requiring the construction of new coordinates. Moreover, we introduce both forward (bottom-up) and backward (top-down) greedy search algorithms for efficient panel discovery, along with normal approximation techniques to make the method computationally tractable in high dimensions. While the methodology relies on labeled data for feature selection, it is agnostic to the downstream classifier and can be paired with any standard predictive model. \\
 
The proposed approach optimizes feature subsets with respect to geometric separation as measured by differences between within-class and between-class interpoint-distance distributions. Such geometric separation, however, does not in general imply improved classification performance, since class-conditional distributions may exhibit strong distance-based separation while remaining poorly separable by a given classifier or decision boundary. For example, classification of points uniformly distributed on concentric spheres using a linear classifier is impossible, no matter how separated the spheres are. The methods are therefore not intended as a general-purpose feature selection strategy, but as a heuristic that exploits geometric structure when such structure is aligned with used classifier and classifiability in practice. The focus of this study is on the setting where this alignment is empirically observed, i.e. location-shifted and deregulated (higher variance) miRNAs in cancer/control classification. Accordingly, the accompanying simulations (Supplement) are intended as controlled diagnostics of the proposed heuristics and their possible failure modes under simple signal structures rather than as an exhaustive demonstration of superiority across general distributional settings.\\
By evaluating feature subsets jointly, the methods may also identify combinations of miRNAs whose individual contributions to class separation are relatively weak. Even joint effects are assessed indirectly through their impact on geometric separation, without imposing assumptions on the form of feature interactions.\\

\noindent
This article is outlined as follows. Section \ref{sec::Materials_and_Methods} introduces the dataset, the preprocessing steps, and the proposed feature selection methodology, including the underlying heuristics, geometric rationale and the implementation of greedy search algorithms. It also describes the competing feature selection methods, classifier used and the evaluation framework, where classification performance is assessed based on the area under the receiver operating characteristic curve (AUC). Section \ref{sec::Results} presents experimental results comparing our approach to standard differential expression analysis, ReliefF, mRMR, LASSO and Elastic Net across multiple tissue types. For each method and tissue, we report the mean AUC and corresponding standard error, averaged across repeated train-test splits. Section \ref{sec::Conclusions} concludes with a summary of findings, limitations, and directions for future work. Additional technical details and simulation studies are provided in the Supplement.

\section{Materials and Methods} \label{sec::Materials_and_Methods}
This section describes the datasets and methodology used in the study, including data source and preprocessing, the proposed approach to feature selection, the classification model applied, and the evaluation framework. \\
The primary goal of the study is to compare the proposed distance-based feature selection methods with well-established approaches, including differential expression analysis and additional widely used feature-ranking and selection methods, for identifying informative miRNA panels. To evaluate the resulting panels, we use binary classification tasks across multiple tissue types using independent publicly available studies, where miRNA expression levels serve as features and the labels indicate tumor vs control status (with any study-specific tumor subclasses, when present, pooled into a single tumor class for benchmarking).

\subsection{The Dataset}
Datasets were obtained from the publicly available NCBI Gene Expression Omnibus (GEO). In total, $11$ independent GEO series were selected (study accession codes listed in Table \ref{tab::Classification_Accuracy_AUC}), spanning multiple tissue sites and tumor entities, including liver (2 studies), lung (2), skin (2), colorectal, breast, bile duct, prostate and adenocarcinoma dataset as annotated in the original study metadata. Across all selected studies, this yields $832$ samples in aggregate, while each individual study constitutes a separate cancer/control classification task (per-study sample sizes range from $14$ to $179$). Only studies profiling tissue-derived specimens (biopsies/surgical tissue) were retained, as these typically provide higher miRNA abundance and more consistent molecular signal compared to circulating biofluids; critically, no cross-study pooling was performed, so each GEO series was analyzed on its own to avoid conflating biological differences with platform- and study-specific batch effects. When a study contained multiple cancer subclasses (e.g., histological subtypes or stage or grade strata), these were pooled into a single “cancer” class to retain a consistent binary tumor–control benchmark within each GEO series. Non-tumor samples were assigned to the control class, including the heterogeneous non-malignant samples in GSE25508. The exceptions were GSE41655, where adenoma samples were excluded as precursor lesions, and GSE10694, where the 10 additional unmatched normal liver samples were excluded, retaining only the 78 matched tumor–non-cancerous tissue pairs.\\
\noindent
The study set was intentionally constructed to enable a meaningful methodological benchmark where preference was given to datasets with clearly defined cancer/control groups and sufficient representation of both classes to support the repeated train/test evaluation, while studies with a minority class too small for this procedure, ambiguous phenotypes, or negligible separability were excluded. Class balance was therefore treated as a practical rather than a strict inclusion criterion, and imbalanced studies were retained when both classes remained sufficiently represented for the specified evaluation procedure. Each GEO series was treated as an independent classification task. For every retained study, samples were assigned a binary label (tumor vs control) based on the corresponding GEO sample metadata, and downstream feature selection and model evaluation were performed using only these two classes. In particular, excluding datasets with negligible separability may favor studies in which classification is relatively easy and consequently, the conclusions are restricted to the curated tumor–control benchmark rather than being representative of all publicly available studies. \\

\subsection{Data preparation}
MiRNA expression measurements were prepared for feature selection and classifier training during the preprocessing step. For studies providing raw sequencing counts, library-size effects were corrected using counts per million (CPM) normalization, i.e. each miRNA count scaled by the sample’s total read count and multiplied by $10^6$ and we denote the normalized value by $ X_i^{(\textnormal{CPM})}$. CPM is beneficial because it removes non-biological variation caused by differences in sequencing depth, ensuring that expression values are comparable across samples within a study. Subsequently, we applied a log transformation,
\begin{equation*}
    X_i = \log_2 (1 + X_i^{(\textnormal{CPM})}),
\end{equation*}
which stabilizes variance, reduces right-skew, and prevents a small number of highly expressed miRNAs from dominating rankings and model fitting. For datasets already provided on a log-intensity scale (e.g. microarray-derived expression matrices), values were retained on the provided scale.\\

\noindent
Within each study, study-specific identifiers were mapped to miRNA names where possible. When multiple probes mapped to the same miRNA, they were collapsed to a single feature to ensure a one-miRNA-one-feature representation. Features that are non-informative within a study (e.g. constant across all samples) were removed to avoid numerical instabilities. Because the distance-based selectors, especially the top-down variant with stability selection, become computationally expensive at high dimensionality, feasibility was ensured via a candidate prefilter: miRNAs were first ranked using a fast univariate screen (limma-based differential expression), and only the top $n$ candidates (where $n = 250$) were passed to the greedy distance-based search and stability selection. This prefilter is an implementation choice made for computational feasibility in the present multi-dataset benchmark rather than an intrinsic part of the proposed method, and it can be omitted when direct search over the full feature set is computationally feasible. In the evaluation framework, this prefiltering is applied inside the training data only, so that dimensionality control does not introduce information leakage.\\

\subsection{Feature selection} \label{sec:Feature_selection}
In the following, we introduce the proposed feature selection methods designed to identify informative subsets of miRNAs for binary classification tasks. These methods are based on the principal idea of detecting distributional differences between groups by comparing the distributions of interpoint distances in the original feature space. The approach consists of three independent ingredients. First, one must choose distinguishing quantities—such as probability-based or overlap-based measures—that reflect differences between the distance distributions of the classes. Second, since direct search for the optimal feature subspace is computationally infeasible due to high dimensionality, a reduction strategy such as greedy search must be applied.  Lastly, the estimators of overlap and probability separation by normal approximation are introduced. 

\subsubsection{Separation of distance distributions} \label{sec::FS_Intro}
\noindent
Let $k \in \N$ be the dimension of the feature space and $n$ and $m$ the sample sizes of two datasets $\mathbf{X}:=\{X_1,...,X_n\}$ and  $\mathbf{Y}:=\{Y_1,..., Y_m\}$ in $\mathbb{R}^k$, which stem from distributions with joint cumulative distribution functions
$F_X$ and $F_Y$, respectively. We assume that all observations, i.e. $X_1,...,X_n, Y_1,..., Y_m$,  are independent.
Our goal is to select those features that are most relevant for the distinction between the two datasets, where we assume that such subset of relevant features, i.e. subspace of $\mathbb{R}^k$ exist. We are, on the other hand, interested in finding feature subsets that maximize geometric separation between the two groups, with classification performance used as a downstream empirical evaluation criterion.   

Our approach is further based on the assumption that the relevant features are distributed differently within the two data sets and that the difference between the joint distributions of the relevant features is the largest among all joint distributions resulting from feature subsets.
We therefore aim at identifying the subset of features maximizing the difference of the corresponding distributions. To motivate distance-distribution based feature selection, we rely on identifiability results for interpoint distances: under suitable regularity assumptions, equality of within-sample and between-sample interpoint distance distributions implies equality of the underlying multivariate laws. The classical homogeneous/translation-invariant statement is due to Maa, Pearl and Bartoszyński \cite{Maa96}, and recent work extends this characterization beyond that setting and, crucially for us, to monotone continuous transformations of homogeneous distances (e.g. $\mathbf{d} \mapsto \mathbf{d}^p$); see \cite{betken2025extending}. We recall the classical statement next:
\begin{theorem}{Maa–Pearl–Bartoszyński, cf. Theorem 2 in \cite{Maa96}}{maa4}
Let $X_1, X_2, X_3$  be i.i.d. random vectors with values in $\mathbb{R}^k$ and Lebesgue probability density $f_X$, let $Y_1, Y_2, Y_3$ be i.i.d. random vectors with values in $\mathbb{R}^k$ and  Lebesgue probability density $f_Y$ and let $X_1, X_2,X_3$ and $Y_1, Y_2, Y_3$ be independent. Moreover, assume that
\begin{enumerate}[start=1,label={(\bfseries R\arabic*):}]
    \item[\textbf{(R1)}]  $\int_{\mathbb{R}^k}f^2_X(x) dx, \int_{\mathbb{R}^k}f^2_Y(y)dy<\infty$,
     \item[\textbf{(R2)}]  The zero vector is a Lebesgue point of the function $u(y)= \int f_Y(x+y) f_X(x) dx$, i.e. it holds that $\frac{1}{\lambda(B_r(0))} \int_{B_r(0)} |u(y) - u(0)| d y \underset{r \rightarrow 0}{\rightarrow} 0$, where $B_r(x)$ denotes the ball in $\mathbb{R}^k$ with radius $r$ around $x$.
\end{enumerate}
Moreover, let $d:\mathbb{R}^k\times \mathbb{R}^k\longrightarrow \mathbb{R}$ be a nonnegative, continuous function with
\begin{enumerate}
    \item[\textbf{(D1)}] $d(x,y)= 0$ if, and only if,  $x=y$,
    \item[\textbf{(D2)}] for all $a \in \R$ and $x,y,b \in \R^k$ $d(ax+b, ay+b) = |a|d(x,y)$.
\end{enumerate}
Then, it holds that
\begin{equation*}
    f_X = f_Y \textit{\quad if, and only if,  \quad } d(X_1, X_2) \overset{\mathcal{D}}{=} d(Y_1, Y_2) \overset{\mathcal{D}}{=}d(X_3, Y_3).
\end{equation*}
\end{theorem}

In order to base feature selection algorithms on the above theorem, we  fix the following notations: For a continuous nonnegative function $d:\R^k\times \R^k\longrightarrow \R$ satisfying assumptions {\em\textbf{(D1)}} and {\em\textbf{(D2)}} in Theorem \ref{thm:maa4}
we define the random variables
\begin{align*}
    \mathbf{d}_X := \mathbf{d}(X_1, X_2), \
    \mathbf{d}_Y := \mathbf{d}(Y_1, Y_2), \
\text{and} \   \mathbf{d}_{XY} := \mathbf{d}(X_3, Y_3) 
\end{align*}
where  $X_1$, $X_2$, $X_3$ are independent random variables with distribution function $F_X$ and  $Y_1$, $Y_2$, $Y_3$ are independent random variables with distribution function $F_Y$. 
We call $\mathbf{d}_X$ and $\mathbf{d}_Y$ {\em within-cloud distances} and $\mathbf{d}_{XY}$  {\em between-cloud distance}.
We base our algorithms for feature selection on the assumption that among all subsets of features,  the 
set of relevant features results in the
largest difference between $\mathbf{d}_X$ (or $\mathbf{d}_Y$) and $\mathbf{d}_{XY}$.
Formally,  a  selection of features corresponds to
an index set $\mathcal{A} \subseteq \{1,...,k\}$. 
For an index set $\mathcal{A}$ and  a distance function $\mathbf{d}:\mathbb{R}^k\times \mathbb{R}^k\longrightarrow \mathbb{R}$ corresponding to the $l^p$-norm on $\mathbb{R}^k$, i.e.  
\begin{equation} \label{eqn::lp}
   \mathbf{d}(x, y):=\left(\sum_{i=1}^k |x_i-y_i|^p \right)^{\frac{1}{p}} 
\end{equation}
for $x=(x_1, \ldots, x_k)^{\top}$ and $y=(y_1, \ldots, y_k)^{\top}$, we write  
\begin{equation}\label{eqn::lp2}
\mathbf{d}^{(\mathcal{A})}(x, y):=\left(\sum_{i\in \mathcal{A}} |x_i-y_i|^p \right)^{\frac{1}{p}}
\end{equation} 
for the distance restricted to $\mathcal{A}$. We will further work with the monotone transform $h^{(\mathcal{A})}(x,y) := (\mathbf{d}^{(\mathcal{A})}(x, y))^p$, which is coordinate-additive and therefore convenient for normal approximation; the Maa-type characterization is preserved under such monotone continuous transformations of homogeneous, translation-invariant distances (Corollary 1 in \cite{betken2025extending}).\\

We wish to discern between the point clouds by comparing the distributions of the induced distances $ \mathbf{d}_X^{(\mathcal{A})}$, $ \mathbf{d}_{Y}^{(\mathcal{A})}$ and $ \mathbf{d}_{XY}^{(\mathcal{A})}$. For identification of the subset $\mathcal{A}$ on which the distributions of $ \mathbf{d}_X^{(\mathcal{A})}$, $ \mathbf{d}_{Y}^{(\mathcal{A})}$ and $ \mathbf{d}_{XY}^{(\mathcal{A})}$ differ the most,  we have to choose a quantity which describes this difference of distributions, and we need to derive an estimator of the chosen quantity. \\

\begin{figure}[h]
    \centering
    \includegraphics[width=1\textwidth]{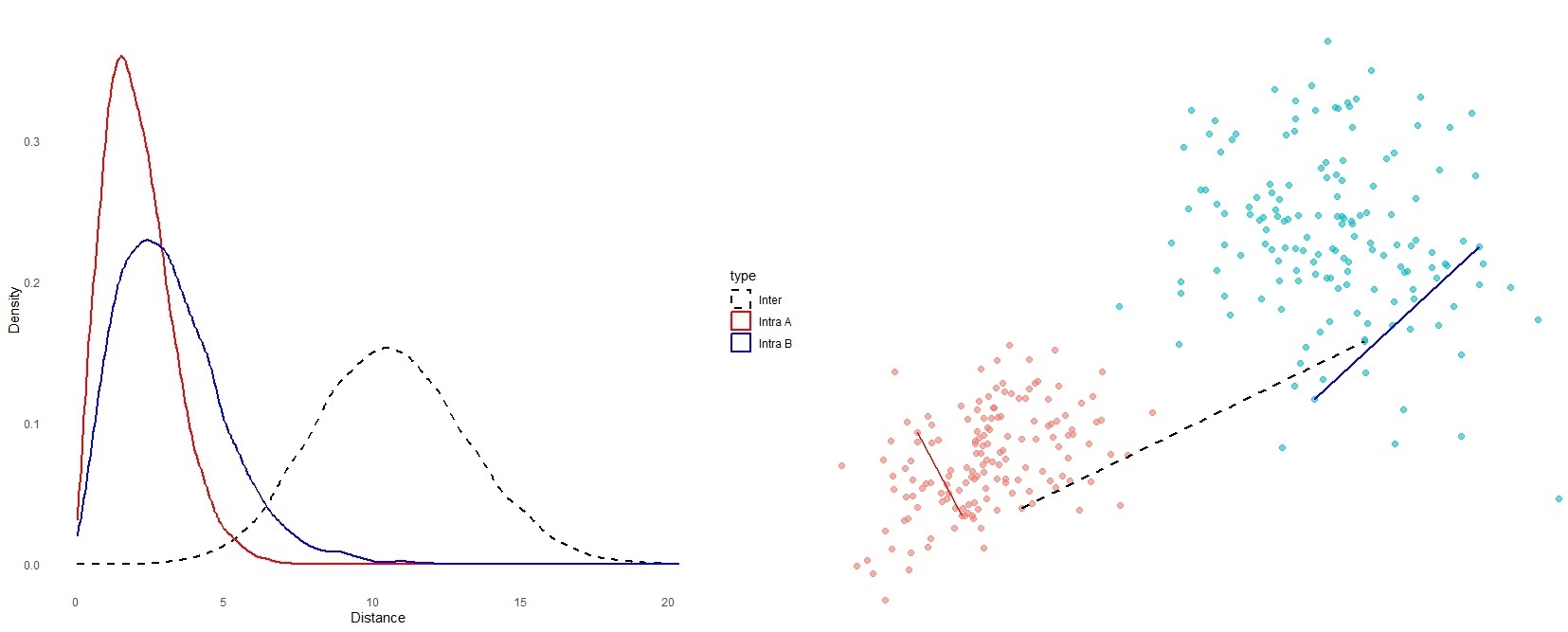}
    \caption{Normally distributed point-clouds, interpoint Euclidean distances and their distributions. Left: Estimated densities of within-clouds and between-clouds interpoint distance distributions. Right: Corresponding point-clouds with distinct locations and covariance structures.} \label{fig::pointclouds}
\end{figure}

One possibility is to base this quantity on the assumption that the within-cloud distances tend to be smaller than the between-cloud distances. For an illustration of point clouds that suffice this assumption see Figure \ref{fig::pointclouds}. Accordingly,  the probabilities 
\begin{align}
  P_1^{(\mathcal{A})} := \Prob( \mathbf{d}_X^{(\mathcal{A})} &\leq \mathbf{d}_{XY}^{(\mathcal{A})}),\label{eqn::prob1} \\
   P_2^{(\mathcal{A})} := \Prob( \mathbf{d}_Y^{(\mathcal{A})} &\leq \mathbf{d}_{XY}^{(\mathcal{A})}) \textnormal{\quad and  \quad} \label{eqn::prob2} \\
   P_3^{(\mathcal{A})} :=  \Prob( \mathbf{d}_X^{(\mathcal{A})} &\leq \mathbf{d}_{Y}^{(\mathcal{A})}). \label{eqn::prob3}
\end{align}
may serve for quantification of the difference between the distributions. In particular, under the null hypothesis, that is, if the two point clouds are of the same distribution, the distributions of the three distances are equal. For continuous distributions it is therefore $ P_1 = P_2 = P_3 = \frac{1}{2}$. We are thus interested in detecting whether the distance of these probabilities from $\frac{1}{2}$ is large. \\
\noindent
An algorithm for feature selection could then aim at joint maximization of these probabilities. More precisely, an algorithm could aim at determining  the subset  
\begin{equation}\label{eq:Astar}
    \mathcal{A}^{\star} = \underset{\mathcal{A} \subseteq \{1,...,k\}}{\argmax}  \mathcal{P}_{\mathcal{A}} .
\end{equation}
where we define $\mathcal{P}_{\mathcal{A}}:= \sum_{i=1}^3 \left(P_i^{(\mathcal{A})} - \frac{1}{2} \right)^2$. \\
\noindent
Another possibility is motivated by the following corollary of Theorem \ref{thm:maa4} in \cite{montero19}:
\begin{corollary}{Lemma 1 in \cite{montero19}}{maa}
{
Under the assumptions of Theorem \ref{thm:maa4}, it holds that
\begin{equation*}
\begin{aligned}
f_X = f_Y
\quad &\textit{if, and only if,} \\
&\frac{1}{2}F_{d(X_1,X_2)}(t)
+\frac{1}{2}F_{d(Y_1,Y_2)}(t)
=F_{d(X_3,Y_3)}(t) \\
&\hspace{4cm}\text{for all } t\in\mathbb{R}.
\end{aligned}
\end{equation*}
}
\end{corollary}

\noindent
{
According to Corollary \ref{cor:maa}, instead of basing an algorithm on separate comparisons of $\mathbf{d}_X$ and $\mathbf{d}_Y$ with $\mathbf{d}_{XY}$, an algorithm can be based on a single comparison of the mixture of the two within-cloud distance distributions with the between-cloud distance distribution. A further quantity on which we can base selection is probability density overlap. \\
}
The overlap between the two densities/random variables   describes how well  point-clouds generated from corresponding distributions are separated.
It is defined by
{
\begin{equation} \label{eqn::overlap}
    \mathcal{O}_{\mathcal{A}} := \int_{\mathbb{R}}
    \left(\left(\frac{1}{2}f_{\mathbf{d}_{X}^{(\mathcal{A})}}(z)
    +\frac{1}{2}f_{\mathbf{d}_{Y}^{(\mathcal{A})}}(z)\right)
    \land f_{\mathbf{d}_{XY}^{(\mathcal{A})}}(z)\right)d\lambda(z).
\end{equation}
}
with $\lambda$ denoting the Lebesgue measure on $\mathbb{R}$.\\
This quantity corresponds directly to the total variation between the distributions. For example, for two probability densities $f_1$ and $f_2$ under appropriate conditions it is on the one hand
\begin{align*}
    \int f_1 \lor f_2 dx + \int f_1 \land f_2 dx &= \int f_1 dx + \int f_2 dx \\
    &= 2
\end{align*}
and therefore
\begin{align*}
    d_{\textnormal{TV}}(f_1, f_2) &= \frac{1}{2} \int \left| f_1 - f_2 \right| dx \\
                                 &= \frac{1}{2}\int (f_1 \lor f_2 - f_1 \land f_2) d x \\
                                  &=  \frac{1}{2} (2 - 2\int f_1 \land f_2 d x)  \\
                                  &= 1 -\mathcal{O}(f_1,f_2)
\end{align*}
where $\mathcal{O}(f_1,f_2)$ denotes the overlap between the densities $f_1$ and $f_2$.\\
$\mathcal{O}_{\mathcal{A}}$ takes values in $[0, 1]$ with $\mathcal{O}_{\mathcal{A}}=0$ if, and only if, the two densities are supported on  disjoint domains (i.e. on domains whose intersection has Lebesgue measure $0$), while $\mathcal{O}_{\mathcal{A}}=1$ if, and only if, the two densities are equal (i.e. the densities only differ on a set  with Lebesgue measure $0$). The closer the estimated overlap of two random variables to $1$, the more likely it is that these two random variables stem from the same distribution. 
Accordingly, for the purpose of feature selection we aim at determining the set $\mathcal{A}^{\star\star}$ for which $\mathcal{O}_{\mathcal{A}^{\star\star}}$
is smallest, i.e. 
\begin{equation} \label{eqn:Astarstar}
    \mathcal{A}^{\star \star} = \underset{\mathcal{A} \subseteq \{1,...,k\}}{\argmin} \textnormal{  }\mathcal{O}_{\mathcal{A}}. 
\end{equation}

\subsubsection{Algorithms} \label{sec::Algortihms}
\noindent
In high-dimensional settings, exhaustive search over all possible feature subsets is computationally infeasible due to the combinatorial explosion of candidate sets. Indeed, microarray datasets possess notoriously high number of features, which is close to $2000$ in the case of miRNAs. To address this, we propose greedy forward (bottom-up) and backward (top-down) selection algorithms that iteratively build or prune the feature set based on the previously defined quantities, either overlap $O_{\mathcal{A}}$ or $\mathcal{P}_\mathcal{A}$. \\

\setalgnum{1}{1}
\begin{algorithm}[!htbp]
\caption{Bottom-up feature selection based on $\hat{\mathcal P}_{\mathcal A}$}
\label{alg:bottomupP}
\small
\begin{algorithmic}[1]
\State Set the maximal panel size $q$ and initialize $\mathcal A=\emptyset$.
\State Choose $k^\star\in\argmax_{k'\in\{1,\ldots,k\}}
\hat{\mathcal P}_{\{k'\}}$ and set $\mathcal A=\{k^\star\}$.
\While{$\#\mathcal A<q$}
    \State Choose $k^\star\in\argmax_{k'\notin\mathcal A}
    \hat{\mathcal P}_{\mathcal A\cup\{k'\}}$.
    \If{$\hat{\mathcal P}_{\mathcal A\cup\{k^\star\}}
    \geq \hat{\mathcal P}_{\mathcal A}$}
        \State $\mathcal A\leftarrow\mathcal A\cup\{k^\star\}$.
    \Else
        \State \textbf{stop}.
    \EndIf
\EndWhile
\end{algorithmic}
\end{algorithm}

\setalgnum{1}{2}
\begin{algorithm}[!htbp]
\caption{Bottom-up feature selection based on $\hat{\mathcal O}_{\mathcal A}$}
\label{alg:bottomupO}
\small
\begin{algorithmic}[1]
\State Set the maximal panel size $q$ and initialize $\mathcal A=\emptyset$.
\State Choose $k^\star\in\argmin_{k'\in\{1,\ldots,k\}}
\hat{\mathcal O}_{\{k'\}}$ and set $\mathcal A=\{k^\star\}$.
\While{$\#\mathcal A<q$}
    \State Choose $k^\star\in\argmin_{k'\notin\mathcal A}
    \hat{\mathcal O}_{\mathcal A\cup\{k'\}}$.
    \If{$\hat{\mathcal O}_{\mathcal A\cup\{k^\star\}}
    \leq \hat{\mathcal O}_{\mathcal A}$}
        \State $\mathcal A\leftarrow\mathcal A\cup\{k^\star\}$.
    \Else
        \State \textbf{stop}.
    \EndIf
\EndWhile
\end{algorithmic}
\end{algorithm}

\setalgnum{2}{1}
\begin{algorithm}[!htbp]
\caption{Top-down feature selection based on $\hat{\mathcal P}_{\mathcal A}$}
\label{alg:topdownP}
\small
\begin{algorithmic}[1]
\State Set the minimal panel size $q$ and initialize
$\mathcal A=\{1,\ldots,k\}$.
\State Calculate $\hat{\mathcal P}_{\mathcal A}$.
\While{$\#\mathcal A>q$}
    \State Choose $k^\star\in\argmax_{k'\in\mathcal A}
    \hat{\mathcal P}_{\mathcal A\setminus\{k'\}}$.
    \If{$\hat{\mathcal P}_{\mathcal A\setminus\{k^\star\}}
    \geq \hat{\mathcal P}_{\mathcal A}$}
        \State $\mathcal A\leftarrow\mathcal A\setminus\{k^\star\}$ and
        update $\hat{\mathcal P}_{\mathcal A}$.
    \Else
        \State \textbf{stop}.
    \EndIf
\EndWhile
\end{algorithmic}
\end{algorithm}

\setalgnum{2}{2}
\begin{algorithm}[!htbp]
\caption{Top-down feature selection based on $\hat{\mathcal O}_{\mathcal A}$}
\label{alg:topdownO}
\small
\begin{algorithmic}[1]
\State Set the minimal panel size $q$ and initialize
$\mathcal A=\{1,\ldots,k\}$.
\State Calculate $\hat{\mathcal O}_{\mathcal A}$.
\While{$\#\mathcal A>q$}
    \State Choose $k^\star\in\argmin_{k'\in\mathcal A}
    \hat{\mathcal O}_{\mathcal A\setminus\{k'\}}$.
    \If{$\hat{\mathcal O}_{\mathcal A\setminus\{k^\star\}}
    \leq \hat{\mathcal O}_{\mathcal A}$}
        \State $\mathcal A\leftarrow\mathcal A\setminus\{k^\star\}$ and
        update $\hat{\mathcal O}_{\mathcal A}$.
    \Else
        \State \textbf{stop}.
    \EndIf
\EndWhile
\end{algorithmic}
\end{algorithm}
\noindent
Specifically, at each step, the algorithms evaluate candidate additions or removals by measuring the change in the chosen separation estimator. The forward variants start from an empty set and incrementally add features that yield the greatest improvement (algorithms 1a and 1b), while the backward variants begin with the full set and iteratively remove features by which removal the separation is improved (algorithms 2a and 2b). \\
\noindent
The parameter $q$ acts as a maximal panel size in the bottom-up algorithms and as a minimal panel size in the top-down algorithms, where the latter prevents the search from proceeding to very small subspaces for which the normal approximation may be less appropriate. At the same time, the use of non-strict criteria (e.g. $\hat{\mathcal{O}}{\mathcal{A}} \geq \hat{\mathcal{O}}{\mathcal{A} \setminus \{k'\}}$) allows for removal of a large number of non-informative features (such as rarely expressed, low-count miRNAs) without requiring an explicit dimensionality reduction step during data preprocessing. \\

\subsubsection{Normal approximation} \label{sec::NormalApp}
In the following we propose the estimators of the overlap $\mathcal{O}_{\mathcal{A}}$ and separation $\mathcal{P}_{\mathcal{A}}$ based on the normal approximation of the $p$-th power of the $l^p$-induced distance (\ref{eqn::lp}), (\ref{eqn::lp2}), i.e. the normal approximation over the sum over features, which presumes that the dimension of the whole feature space and examined subspaces is large enough. For small subspaces encountered at the beginning of the bottom-up search, we nevertheless use the same approximation as a computationally convenient working heuristic. We set
\begin{align}
\mathbf{d}_{X}(\mathcal{A})
&:=\sum_{j\in \mathcal{A}} |X_{1}^{(j)}-X_{2}^{(j)}|^p, \nonumber\\
\mathbf{d}_{Y}(\mathcal{A})
&:=\sum_{j\in \mathcal{A}} |Y_{1}^{(j)}-Y_{2}^{(j)}|^p, \nonumber\\
\mathbf{d}_{XY}(\mathcal{A})
&:=\sum_{j\in \mathcal{A}} |X_{3}^{(j)}-Y_{3}^{(j)}|^p.
\label{eqn::p-power}
\end{align}
where $X_{i}=(X_{i}^{(1)}, X_{i}^{(2)}, \ldots, X_{i}^{(k)})$ and $Y_{i}=(Y_{i}^{(1)}, Y_{i}^{(2)}, \ldots, Y_{i}^{(k)})$ $i=1, 2, 3$, and 
for a large number of elements in $\mathcal{A}$, 
$\mathbf{d}_{X}(\mathcal{A})$, $\mathbf{d}_{Y}(\mathcal{A})$ and $\mathbf{d}_{XY}(\mathcal{A})$ are approximately normally distributed with means 
\begin{align*}
\mu_{\mathbf{d}_X}(\mathcal{A})& := \sum_{j\in \mathcal{A}}
   \mu_{\mathbf{d}_X}^{(j)},  \quad \  \qquad \mu_{\mathbf{d}_X}^{(j)}:=\E\left(|X_{1}^{(j)}-X_{2}^{(j)}|^p\right),&\\
 \mu_{\mathbf{d}_Y}(\mathcal{A})&:= \sum_{j\in \mathcal{A}}
   \mu_{\mathbf{d}_Y}^{(j)}, \quad \ \qquad \mu_{\mathbf{d}_Y}^{(j)}:=\E\left(|Y_{1}^{(j)}-Y_{2}^{(j)}|^p\right),&\\   
   \mu_{\mathbf{d}_{XY}}(\mathcal{A})&:= \sum_{j\in \mathcal{A}}
   \mu_{\mathbf{d}_{XY}}^{(j)},  \qquad \mu_{\mathbf{d}_{XY}}^{(j)}:=\E\left(|X_{1}^{(j)}-Y_{1}^{(j)}|^p\right),&
   \end{align*}
  and variances
  \begin{align*}
\sigma^2_{\mathbf{d}_X}(\mathcal{A})&:=\sum_{j\in \mathcal{A}}(\sigma_{\mathbf{d}_X}^{(j)})^2,  
\quad \  \qquad (\sigma_{\mathbf{d}_X}^{(j)})^2:=\Var\left(|X_{1}^{(j)}-X_{2}^{(j)}|^p\right),
\\
\sigma^2_{\mathbf{d}_Y}(\mathcal{A})&:=\sum_{j\in \mathcal{A}}(\sigma_{\mathbf{d}_Y}^{(j)})^2,
\quad \  \qquad  (\sigma_{\mathbf{d}_Y}^{(j)})^2:=\Var\left(|Y_{1}^{(j)}-Y_{2}^{(j)}|^p\right),\\
\sigma^2_{\mathbf{d}_{XY}}(\mathcal{A})&:=\sum_{j\in \mathcal{A}}(\sigma_{\mathbf{d}_{XY}}^{(j)})^2,
\qquad (\sigma_{\mathbf{d}_{XY}}^{(j)})^2:=\Var\left(|X_{1}^{(j)}-Y_{1}^{(j)}|^p\right).
  \end{align*}
  For computational convenience, we approximate these variances by the sums of the coordinate-wise variances, thereby neglecting cross-feature covariance terms. This approximation concerns dependence among coordinate-wise contributions within a single transformed distance. A distinct dependence arises in the empirical distance samples used in estimation. Even when the original observations are independent, pairwise distances are mutually dependent whenever they share an observation. The resulting normal approximation is therefore used as a computational scoring device for ranking candidate subsets in the greedy search and is not to be interpreted as an exact probabilistic model for (correlated) miRNA measurements. In addition to allowing for normal approximation,
this choice of distance satisfies all  assumptions of Theorem \ref{thm:maa4} for $p=1$ (\textit{Manhattan} distance) and all except for (D2) for $p>1$. We will, in other words, by estimating in the following the overlap (\ref{eqn::overlap}) over distances (\ref{eqn::p-power}) instead the $l^p$-distances.

As estimators for the unknown means and variances of the normal approximations we choose
\begin{align*}
    &\hat{\mu}_{\mathbf{d}_X}(\mathcal{A}):= \sum_{j\in \mathcal{A}}
  \hat{\mu}_{\mathbf{d}_X}^{(j)}, \
\hat{\mu}_{\mathbf{d}_Y}(\mathcal{A}):= \sum_{j\in \mathcal{A}}
  \hat{\mu}_{\mathbf{d}_Y}^{(j)}, \ \text{and} \    
   \hat{\mu}_{\mathbf{d}_{XY}}(\mathcal{A}):= \sum_{j\in \mathcal{A}}
   \hat{\mu}_{\mathbf{d}_{XY}}^{(j)},\\
   &\hat{\sigma}^2_{\mathbf{d}_X}(\mathcal{A}):=\sum_{j\in \mathcal{A}}\left(\hat{\sigma}_{\mathbf{d}_X}^{(j)}\right)^2,  \
\hat{\sigma}^2_{\mathbf{d}_Y}(\mathcal{A}):=\sum_{j\in \mathcal{A}}\left(\hat{\sigma}_{\mathbf{d}_Y}^{(j)}\right)^2,
\ \text{and} \ \hat{\sigma}^2_{\mathbf{d}_{XY}}(\mathcal{A}):=\sum_{j\in \mathcal{A}}\left(\hat{\sigma}_{\mathbf{d}_{XY}}^{(j)}\right)^2,\\
\end{align*}
where
\begin{align*}
     \hat{\mu}_{\mathbf{d}_X}^{(j)} := \frac{1}{\binom{n}{2}} \sum_{i < k} |X_i^{(j)} - X_k^{(j)}|^p, & \quad(\hat{\sigma}_{\mathbf{d}_X}^{(j)})^2 :=\frac{1}{\binom{n}{2} -1} \sum_{i < k} ( |X_i^{(j)} - X_k^{(j)}|^p -\hat{\mu}_{\mathbf{d}_X}^{(j)} )^2, \\
     \hat{\mu}_{\mathbf{d}_Y}^{(j)} := \frac{1}{\binom{m}{2}} \sum_{i < k} |Y_i^{(j)} - Y_k^{(j)}|^p, & \quad(\hat{\sigma}_{\mathbf{d}_Y}^{(j)})^2 :=\frac{1}{\binom{m}{2} -1} \sum_{i < k} ( |Y_i^{(j)} - Y_k^{(j)}|^p -\hat{\mu}_{\mathbf{d}_Y}^{(j)} )^2.
\end{align*}

\begin{align*}
\hat{\mu}_{\mathbf{d}_{XY}}^{(j)}
&:= \frac{1}{mn} \sum_{i = 1}^n \sum_{k = 1}^m
|X_i^{(j)} - Y_k^{(j)}|^p,\\
(\hat{\sigma}_{\mathbf{d}_{XY}}^{(j)})^2
&:= \frac{1}{mn -1} \sum_{i = 1}^n \sum_{k = 1}^m
\left(
|X_i^{(j)} - Y_k^{(j)}|^p
-\hat{\mu}_{\mathbf{d}_{XY}}^{(j)}
\right)^2.
\end{align*}

Further note that 
\begin{align*}
 &P_1^{(\mathcal{A})} =  \Prob( \mathbf{d}_X(\mathcal{A}) \leq \mathbf{d}_{XY}(\mathcal{A})) = \Prob(0 \leq \mathbf{d}_{XY}(\mathcal{A}) - \mathbf{d}_X(\mathcal{A})),
\end{align*}
and analogously $ P_2^{(\mathcal{A})} =  \Prob(0 \leq \mathbf{d}_{XY}(\mathcal{A}) - \mathbf{d}_Y(\mathcal{A}))$ and $ P_3^{(\mathcal{A})} =  \Prob(0 \leq \mathbf{d}_{Y}(\mathcal{A}) - \mathbf{d}_X(\mathcal{A}))$. Accordingly, we estimate $ P_i^{(\mathcal{A})}$, $i=1, 2, 3$, by
\begin{equation*}
    \hat{P}_1^{(\mathcal{A})}= 1- \Phi_{ \hat{\mu}_{1} , \hat{\sigma}^2_{1} }(0) \  \text{, } \ \hat{P}_2^{(\mathcal{A})}= 1- \Phi_{ \hat{\mu}_{2} , \hat{\sigma}^2_{2} }(0) \text{ and } \hat{P}_3^{(\mathcal{A})}= 1- \Phi_{ \hat{\mu}_{3} , \hat{\sigma}^2_{3} }(0),
\end{equation*}
where $\Phi_{ \hat{\mu}_i , \hat{\sigma}_i }$ denotes the cumulative distribution function of the normal distribution with parameters  $\hat{\mu}_i$ and $\hat{\sigma}_i$, $i=1, 2, 3$, corresponding to estimates of 
$\mu_1:=\E\left(\mathbf{d}_{XY}(\mathcal{A}) - \mathbf{d}_X(\mathcal{A})\right)$,
$\mu_2:=\E\left(\mathbf{d}_{XY}(\mathcal{A}) - \mathbf{d}_Y(\mathcal{A})\right)$ and
$\mu_3:=\E\left(\mathbf{d}_{Y}(\mathcal{A}) - \mathbf{d}_X(\mathcal{A})\right)$,
as well as to estimates of
$\sigma^2_{1}:=\Var\left(\mathbf{d}_{XY}(\mathcal{A}) - \mathbf{d}_X(\mathcal{A})\right)$,
$\sigma^2_{2}:=\Var\left(\mathbf{d}_{XY}(\mathcal{A}) - \mathbf{d}_Y(\mathcal{A})\right)$ and
$\sigma^2_{3}:=\Var\left(\mathbf{d}_{Y}(\mathcal{A}) - \mathbf{d}_X(\mathcal{A})\right)$.
 As estimates we further choose
 $\hat{\mu}_{1}:=\hat{\mu}_{\mathbf{d}_{XY}}-\hat{\mu}_{\mathbf{d}_{X}}$, $\hat{\mu}_{2}:=\hat{\mu}_{\mathbf{d}_{XY}}-\hat{\mu}_{\mathbf{d}_{Y}}$,
 $\hat{\mu}_{3}:=\hat{\mu}_{\mathbf{d}_{Y}}-\hat{\mu}_{\mathbf{d}_{X}}$
 and  $\hat{\sigma}^2_{1}:=\hat{\sigma}^2_{\mathbf{d}_{XY}}+\hat{\sigma}^2_{\mathbf{d}_{X}}$, $\hat{\sigma}^2_{2}:=\hat{\sigma}^2_{\mathbf{d}_{XY}}+\hat{\sigma}^2_{\mathbf{d}_{Y}}$, $\hat{\sigma}^2_{3}:=\hat{\sigma}^2_{\mathbf{d}_{X}}+\hat{\sigma}^2_{\mathbf{d}_{Y}}$.

Finally, we estimate the set   $\mathcal{A}^{\star}$ as
\begin{equation}\label{eq:Astar_estimated}
    \hat{\mathcal{A}}^{\star} = \underset{\mathcal{A} \subseteq \{1,...,k\}}{\argmax}  \sum_{i=1}^3 \left(\hat{P}_i^{(\mathcal{A})} - \frac{1}{2} \right)^2.
\end{equation}
\noindent
{
Another approach to feature selection can be based on a comparison of the mixture density
$\frac{1}{2}f_{\mathbf{d}_{X}(\mathcal{A})}(z)+\frac{1}{2}f_{\mathbf{d}_{Y}(\mathcal{A})}(z)$
with the density $f_{\mathbf{d}_{XY}(\mathcal{A})}(z)$, as considered in Section \ref{sec::FS_Intro}, through the overlap of these densities.
For an in-depth description of this approach, let $f_{\mathbf{d}_{X}(\mathcal{A})}$, $f_{\mathbf{d}_{Y}(\mathcal{A})}$ and $f_{\mathbf{d}_{XY}(\mathcal{A})}$ denote the densities of the random variables $\mathbf{d}_{X}(\mathcal{A})$, $\mathbf{d}_{Y}(\mathcal{A})$ and $\mathbf{d}_{XY}(\mathcal{A})$, respectively.

For basing feature selection on the overlap between
$\frac{1}{2}f_{\mathbf{d}_{X}(\mathcal{A})}(z)+\frac{1}{2}f_{\mathbf{d}_{Y}(\mathcal{A})}(z)$
and $f_{\mathbf{d}_{XY}(\mathcal{A})}(z)$, we approximate each of the three distance distributions by a normal distribution. Writing $\phi_{\mu,\sigma^2}$ for the density of a normal distribution with mean $\mu$ and variance $\sigma^2$, the mixture of the within-cloud distance densities is approximated by
\begin{equation*}
    \frac{1}{2}\phi_{\mu_{\mathbf{d}_{X}}(\mathcal{A}),\sigma^2_{\mathbf{d}_{X}}(\mathcal{A})}(z)
    +\frac{1}{2}\phi_{\mu_{\mathbf{d}_{Y}}(\mathcal{A}),\sigma^2_{\mathbf{d}_{Y}}(\mathcal{A})}(z),
\end{equation*}
while the between-cloud distance density is approximated by
$\phi_{\mu_{\mathbf{d}_{XY}}(\mathcal{A}),\sigma^2_{\mathbf{d}_{XY}}(\mathcal{A})}(z)$.
The resulting overlap is evaluated by one-dimensional numerical integration.
}

\noindent
{
Accordingly, we define the estimator $\hat{\mathcal{O}}_{\mathcal{A}}$ by
\begin{equation*}
\begin{aligned}
\hat{\mathcal{O}}_{\mathcal{A}}
&=\int_{\mathbb{R}}
\left(
\left(
\frac{1}{2}\phi_{\hat{\mu}_{\mathbf{d}_{X}}(\mathcal{A}),\hat{\sigma}^2_{\mathbf{d}_{X}}(\mathcal{A})}(z)
+\frac{1}{2}\phi_{\hat{\mu}_{\mathbf{d}_{Y}}(\mathcal{A}),\hat{\sigma}^2_{\mathbf{d}_{Y}}(\mathcal{A})}(z)
\right)
\right.\\
&\qquad\left.
\land\,
\phi_{\hat{\mu}_{\mathbf{d}_{XY}}(\mathcal{A}),\hat{\sigma}^2_{\mathbf{d}_{XY}}(\mathcal{A})}(z)
\right)dz.
\end{aligned}
\end{equation*}
Under the null hypothesis, the three normal approximations coincide, so the mixture density
$\frac{1}{2}\phi_{\mu_{\mathbf{d}_{X}}(\mathcal{A}),\sigma^2_{\mathbf{d}_{X}}(\mathcal{A})}(z)
+\frac{1}{2}\phi_{\mu_{\mathbf{d}_{Y}}(\mathcal{A}),\sigma^2_{\mathbf{d}_{Y}}(\mathcal{A})}(z)$
coincides with
$\phi_{\mu_{\mathbf{d}_{XY}}(\mathcal{A}),\sigma^2_{\mathbf{d}_{XY}}(\mathcal{A})}(z)$,
and the corresponding approximated overlap equals $1$. 
}

Consequently, we estimate the set $\mathcal{A}^{\star\star}$ as
\begin{equation*}
    \hat{\mathcal{A}}^{\star \star} = \underset{\mathcal{A} \subseteq \{1,...,k\}}{\argmin} \textnormal{  }\hat{\mathcal{O}}_{\mathcal{A}}. 
\end{equation*}

\newpage

\subsection{Stability selection} \label{sec::stability}
\noindent
To reduce false positives and improve robustness of the selected miRNA panels, we use a stability selection framework that mitigates the effect of sampling variation and noise in high-dimensional settings, following the general principle of Meinshausen and Bühlmann \cite{meinshausen2010stability}. In general, top-down algorithms selection tends to include more false positives, since the algorithms in contrast to bottom-up variants rather remove irrelevant features, i.e. such that do not contribute to better separation and terminate when this is no longer possible. Both the number of true and false positives is thus higher compared to the results of bottom-up variants. Higher numbers of false positives have as well been observed in numerical experiments (cf. supplement). With respect to real data, unmodified top-down algorithms tend to select large miRNA panels ($\sim 100$ relevant features), which reduces informativeness of the panel. \\
Stability selection is applied to both proposed greedy distance-based procedures (bottom-up and top-down) by repeatedly running the selector on multiple subsamples and tracking how often each feature is selected. In each repetition, we draw a subsample containing a fixed fraction $\tau =0.5$ (the subsampling rate) of the available samples, run the feature selection algorithm on that subsample, and compute for every miRNA its selection frequency across repetitions. Features with selection frequency above a predefined threshold $\pi_{trh}$ are retained as “stable,” i.e. consistently selected and therefore less likely to be artifacts of a particular subsample. This filtering is especially important for the top-down procedure. Because it operates by removing features until further removal would harm separability, it tends to retain comparatively large panels and is therefore more prone to including false positives, which also reduces interpretability on real datasets. Consequently, we use a stringent stability threshold for the top-down method to tame overly large panels, setting $\pi_{trh}= 0.8$, whereas the bottom-up method is typically more conservative and can be filtered with a less stringent threshold, here $\pi_{trh}=0.5$. In the experiments, stability selection was based on $B=200$ subsamples, with a maximal panel size of 20 features for the bottom-up search and a minimal panel size of 20 features for the top-down search.\\
\noindent
Stability selection reduces sensitivity of the selected feature set to sampling variability by retaining only features that are consistently selected across repeated subsamples. This is particularly useful in high-dimensional settings, where feature selection can be unstable because many variables have similar marginal evidence and correlations can cause small changes in the sample to alter the selected set. Selection frequencies provide an explicit robustness criterion that favors features with reproducible support under subsampling.\\

\subsection{Classifiers} \label{sec::classifiers}
Following feature selection, we assess the predictive value of each selected miRNA panel using a single downstream classifier, unpenalized logistic regression. Logistic regression is used because it provides a direct linear decision boundary in the selected feature space, which aligns naturally with our distance-/geometry-based selection criteria, and because it introduces no additional tuning degrees of freedom (in particular, no regularization parameter) that could confound comparisons. The classifier is used solely as a common downstream prediction rule and no inference is based on its fitted coefficients. In rank-deficient training designs, non-estimable coefficients returned by the GLM fit are set to zero before prediction, providing a fixed computational convention that is applied identically across feature-selection methods. Importantly, logistic regression is not tied to one feature selection method: the same classifier is fitted on panels obtained from each method considered in the benchmark, including differential expression (limma) and additional standard selectors (i.e., ReliefF, mRMR, LASSO, Elastic Net), as well as the proposed bottom-up and top-down distance-based procedures.  We benchmark our distance-distribution feature selection against baselines that are routinely used for miRNA biomarker discovery on GEO cancer/control datasets and that represent complementary selection principles. We include limma differential expression as the canonical univariate screen, reflecting the common practice of ranking miRNAs by marginal evidence of class separation. This directly contrasts with our objective of identifying joint separation effects that need not be detectable feature-by-feature. To cover a nonparametric, distance-driven ranking principle we include ReliefF, which also exploits inter-sample distances, but through local nearest-neighbor comparisons rather than via global distance distributions. We further include mRMR, which constructs panels by greedily optimizing an information-theoretic relevance--redundancy criterion (typically based on mutual information), aiming to retain features that are informative for the class label while discouraging redundant selections, and is therefore a natural comparator for any method that targets jointly informative signatures. Finally, we include two embedded sparse selectors, LASSO and Elastic Net, because they represent distinct regularization regimes: LASSO imposes sparsity via an $\ell^1$ penalty and tends to select a single representative from a correlated group, whereas Elastic Net employs combined $\ell^1+\ell^2$ regularization, which often yields more stable selection and can retain groups of correlated predictors, a plausible regime for clustered miRNA signals. ReliefF used 10 nearest neighbours, mRMR used five-bin equal-frequency discretization, and ElasticNet and LASSO used $\alpha= 0.5$ and $\alpha = 1$, respectively, with $\lambda$ selected by five-fold cross-validation using $\lambda_{\min}$. For comparability across methods, we use each baseline only as a selection mechanism and then refit the same downstream logistic regression classifier on the selected subspace. To compare feature selection methods independently of model complexity, all classical comparator methods were evaluated using panels of identical size (to the size of the found bottom-up panel). This isolates the effect of feature ranking rather than allowing methods to optimize panel size. This size matching deliberately conditions the comparison on panel dimensionality, so that the resulting AUCs assess the quality of the selected features at a common panel size rather than each method's preferred or optimally tuned panel size. For penalized methods such procedure differs from the conventional practice of using the corresponding penalized logistic regression fit as the classifier, but it isolates feature-selection performance from differences in the induced decision rule. All analyses are performed in a binary tumor vs control setting within each study (with any study-specific tumor subclasses pooled into a single tumor class when present), so that differences in performance can be attributed to the feature selection step rather than to differences in model class.

\subsection{Evaluation}
Classifier performance was evaluated using repeated stratified random train/test splits. In each of $250$ iterations, samples were split into $70\%$ training and $30\%$ test data, preserving the cancer/control class proportions and ensuring that both classes are present in both subsets. For datasets containing paired or otherwise repeated specimens from the same patient, splitting was performed at the patient level, so that all samples belonging to a given patient were assigned jointly to either the training or the test set while unpaired samples were treated as individual sampling units. Crucially, feature selection was rerun inside each split using training data only, including any prefiltering, after which a logistic regression classifier was fitted on the training set using the panel produced by the respective feature-selection method and evaluated on the test set. Accordingly, particularly for the smallest datasets (GSE34535 and GSE34536) where the selected panel may be large relative to the training sample, the logistic regression is interpreted as a fixed predictive scoring rule for comparing feature-selection procedures rather than as a well-identified parametric model whose coefficients are of inferential interest. Prior to model fitting, features were standardized using training-set means and standard deviations and the same transformation was applied to the test set, preventing leakage through normalization. The primary performance metric was the area under the ROC curve (AUC). For each dataset and method we report the mean AUC, together with its standard error (SE) across the 250 splits. Because the repeated train/test splits overlap and are not independent, the reported SE values are not interpreted as inferential confidence measures for population-level AUC, but only as descriptive summaries of the variation in AUC across the 250 repeated splits. This framework is used to compare multiple feature-selection approaches, including limma differential expression, ReliefF, mRMR, LASSO, Elastic Net, and the proposed bottom-up ($P_\mathcal{A}$-based) and top-down (overlap-based) distance procedures. \\
\noindent
Beyond predictive performance, we quantify agreement between the proposed bottom-up panel and panels produced by the classical feature selection methods. Specifically, let $P_{\mathrm{BU}}$ denote the stabilized bottom-up panel for a given dataset and let $K_{\mathrm{BU}} = \# P_{\mathrm{BU}}$. For each method $M \in \{\mathrm{DE}, \mathrm{ReliefF}, \mathrm{mRMR},$
\linebreak[4]
$\mathrm{LASSO}, \mathrm{ElasticNet}\}$, we form a size-matched panel
$P_M(K_{\mathrm{BU}})$ by taking the top $K_{\mathrm{BU}}$ miRNAs from that
method's ranked list, and report the \textit{percentage of similarity} (PoS)
\begin{equation*}
\mathrm{PoS}(M;\mathrm{BU}) := 100 \times \frac{\#\bigl(P_{\mathrm{BU}} \cap P_M(K_{\mathrm{BU}})\bigr)}{K_{\mathrm{BU}}}.
\end{equation*}
This yields a single similarity-to-bottom-up percentage per method (Table \ref{tab:procent}), answering how much of the bottom-up selection is recovered by each standard approach at the same panel size. The top-down method is not included in the PoS comparison because it typically returns substantially larger panels and does not provide a natural global feature ranking from which a top-$K_{\mathrm{BU}}$ truncation could be defined. Since its final panel size is mainly controlled via a stringent stability threshold (rather than by selecting the first $K$ features of an ordered list), enforcing a size-matched overlap would require introducing an additional, non-canonical ranking step and would therefore be less interpretable. \\
\noindent
All analyses and simulations were performed using R (version 4.5.1). The code used to reproduce the analyses and simulations in this article is available at \url{https://github.com/AljosaMar/InterpointMiR}.

\section{Results} \label{sec::Results}
\noindent
We benchmarked the proposed distance-based feature selection procedures against several standard feature-ranking/selection approaches on $11$ independent GEO cancer/control studies spanning multiple tissue sites (including lung, liver, skin, colorectal, breast, bile duct and prostate; cf. Table \ref{tab::Classification_Accuracy_AUC}). The compared methods are limma differential expression (DE), ReliefF, mRMR, LASSO and Elastic Net, as well as the proposed bottom-up and top-down distance-based selectors (both instantiated with the $l^2$-distance). For each study, performance was quantified by the mean AUC of an unpenalized logistic regression over $250$ repeated train-test splits. To ensure a fair comparison of panel quality rather than panel size, we size-matched the classical methods to the stabilized bottom-up panel. Letting $P_{\mathrm{BU}}$ be the bottom-up panel and $K_{\mathrm{BU}}=\#P_{\mathrm{BU}}$, we evaluated DE/ReliefF/mRMR/LASSO/ElasticNet using their top-$K_{\mathrm{BU}}$ ranked miRNAs (computed on the training data within each split). The bottom-up and top-down methods were evaluated on the panels they produced (with their panel sizes reported in Table \ref{tab::Classification_Accuracy_AUC}).

\begin{figure}[h!]
\centering
\includegraphics[width=1.05\textwidth]{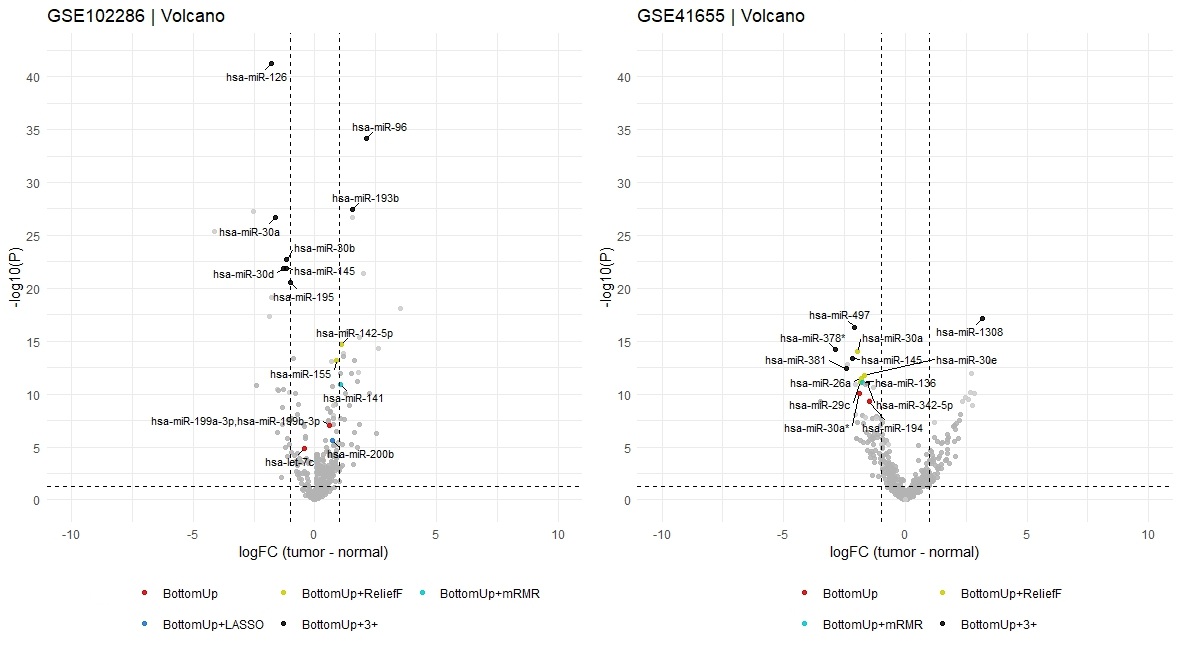}
\caption{Example-volcano plots (log-fold-changes against negative log-p-values) for the datasets GSE102286 (left) and GSE41655 (right). Each point represents a miRNA (feature), where the $x$-axis shows the $\log_2$ fold change, computed as the logarithm of the ratio of mean expression between the conditions cancer/healthy, and the $y$-axis shows the negative $\log_{10}$ of the p-value from a limma moderated t-test for differential expression. miRNAs farther from zero on the $x$-axis have larger expression changes, while miRNAs higher on the $y$-axis are more statistically significant. Points in the top corners therefore indicate miRNAs that are both strongly regulated and highly significant and are usually picked up by all of the examined feature selection methods. Bottom-up panels are marked together with their intersections with other panels (DE, ReliefF, mRMR, LASSO and ElasticNet), illustrating significant difference between the chosen panels. The labels \textsc{BottomUp+$<$Method$>$} indicate the pairwise intersections, while \textsc{BottomUp+$3+$} indicates miRNAs that are picked up by $3$ or more methods.}
\label{fig:volcano}
\end{figure}

Table \ref{tab::Classification_Accuracy_AUC} summarizes AUCs together with the resulting median panel sizes. On several datasets exhibiting a strong tumor-control signal (e.g. colorectal, lung, and one liver study), most methods achieve near-ceiling performance, and the bottom-up selector matches this performance while selecting comparatively small panels (typical $K_{\mathrm{BU}}$ between $10$ and $15$). Importantly, bottom-up can also yield extremely compact panels without sacrificing predictive performance. In the breast dataset (GSE45666), a panel of $K_{\mathrm{BU}}=4$ miRNAs attains AUC comparable to the best competing methods. In more challenging settings (e.g. bile duct and prostate), all methods show reduced AUCs, with bottom-up remaining competitive but not uniformly best, indicating weaker signal and/or a more difficult prediction setting, potentially compounded by unequal class sizes in some studies. The top-down procedure tends to return substantially larger panels (up to $67$ miRNAs), yet in the present configuration its predictive performance is often below the other approaches, suggesting that the current overlap-based objective and/or its stability-filtered output is not optimally aligned with the downstream logistic classifier. \\
\noindent
Beyond prediction, Table \ref{tab:procent} reports the \%-similarity (PoS) between the stabilized bottom-up panel and the size-matched panels from each classical method. Across studies, PoS values vary widely (from $\sim 0\%$ to $\sim 91\%$ depending on dataset and method), indicating that bottom-up selections are neither trivially identical to standard univariate ranking nor completely disjoint. In some datasets, bottom-up largely recovers the DE ranking (e.g. high PoS in the colorectal study), consistent with the existence of strong marginal effects; in others, overlap with DE is low while overlap with sparse linear selectors can be high (e.g. basal skin showing high PoS with LASSO), suggesting that bottom-up may emphasize combinations of miRNAs that support joint separation rather than purely marginal contrasts. \\
\noindent
As a biological plausibility check, we inspected two representative bottom-up large enough signatures highlighted in the volcano plots (Figure \ref{fig:volcano}): one colorectal cancer (CRC)-like (GSE41655) and one lung/non-small-cell-lung-cancer (NSCLC)-like (GSE102286) panel. In both cases, the selected panels contain multiple miRNAs that have been repeatedly reported as CRC or NSCLC markers and/or implicated mechanistically, providing a sanity check that the procedure does not produce evidently spurious signatures. The CRC-like panel includes, among others, miRNAs frequently discussed in colorectal neoplasia (miR-194, miR-29c, miR-497, and miR-145, see \cite{song2012inverse, matsuo2013mir, bai2020lncrna, zeinali2019regulatory}), while the lung/NSCLC-like panel is enriched for miRNAs commonly evaluated in NSCLC biomarker contexts (miR-126, let-7c, miR-141, miR-200b, miR-96, see \cite{miko2011mir,zhao2014microrna, mao2020exosomal, pan2015mir, guo2014mir}).

\renewcommand{\arraystretch}{1.08}
\setlength{\tabcolsep}{4pt}

\begin{longtable}{|c|c|c|l|c|}
\caption{Comparison of AUC (with standard error rounded upwards) of logistic regressions fitted over panels selected by DE, ReliefF, mRMR, LASSO, ElasticNet, Bottom-up $l^2$ and Top-down $l^2$ methods. The median size of the Bottom-up and Top-down panels is given in the table, the rest of the panels have the same size panels as Bottom-up by choice.}
\label{tab::Classification_Accuracy_AUC}\\
\hline
\multirow{2}{*}{Study}
& \multirow{2}{*}{Tissue}
& Sample
& \multirow{2}{*}{Method}
& Mean AUC and \\
& & size & & standard error / panel size \\ \hline
\endfirsthead

\hline
\multirow{2}{*}{Study}
& \multirow{2}{*}{Tissue}
& Sample
& \multirow{2}{*}{Method}
& Mean AUC and \\
& & size & & standard error / panel size \\ \hline
\endhead

\multirow{7}{*}{\rotatebox[origin=c]{90}{GSE10694}}
& \multirow{7}{*}{\rotatebox[origin=c]{90}{Liver}}
& \multirow{7}{*}{$78/78$}
& DE & $0.96 \pm 0.01$ \\*
& & & ReliefF & $0.95 \pm 0.01$ \\*
& & & mRMR & $0.99 \pm 0.01$ \\*
& & & LASSO & $0.99 \pm 0.01$ \\*
& & & ElasticNet & $0.99 \pm 0.01$ \\*
& & & BottomUp $l^2$ & $0.99 \pm 0.01 /14$ \\*
& & & TopDown $l^2$ & $0.99 \pm 0.01 /15$ \\
\hline

\multirow{7}{*}{\rotatebox[origin=c]{90}{GSE25508}}
& \multirow{7}{*}{\rotatebox[origin=c]{90}{Lung}}
& \multirow{7}{*}{$26/34$}
& DE & $0.80 \pm 0.01$ \\*
& & & ReliefF & $0.86 \pm 0.02$ \\*
& & & mRMR & $0.85 \pm 0.02$ \\*
& & & LASSO & $0.84 \pm 0.02$ \\*
& & & ElasticNet & $0.81 \pm 0.02$ \\*
& & & BottomUp $l^2$ & $0.85 \pm 0.02 / 10$ \\*
& & & TopDown $l^2$ & $0.73 \pm 0.02 /5$ \\
\hline

\multirow{7}{*}{\rotatebox[origin=c]{90}{GSE34535}}
& \multirow{7}{*}{\rotatebox[origin=c]{90}{Basal, skin}}
& \multirow{7}{*}{$7/7$}
& DE & $0.84 \pm 0.03$ \\*
& & & ReliefF & $0.82 \pm 0.02$ \\*
& & & mRMR & $0.78 \pm 0.03$ \\*
& & & LASSO & $0.95 \pm 0.02$ \\*
& & & ElasticNet & $0.80 \pm 0.03$ \\*
& & & BottomUp $l^2$ & $0.95 \pm 0.02/11$ \\*
& & & TopDown $l^2$ & $0.86 \pm 0.02 /56$ \\
\hline

\multirow{7}{*}{\rotatebox[origin=c]{90}{GSE34536}}
& \multirow{7}{*}{\rotatebox[origin=c]{90}{Cutaneous sq.}}
& \multirow{7}{*}{$7/7$}
& DE & $0.78 \pm 0.03$ \\*
& & & ReliefF & $0.79 \pm 0.03$ \\*
& & & mRMR & $0.77 \pm 0.03$ \\*
& & & LASSO & $0.72 \pm 0.03$ \\*
& & & ElasticNet & $0.72 \pm 0.03$ \\*
& & & BottomUp $l^2$ & $0.76 \pm 0.03 /20 $ \\*
& & & TopDown $l^2$ & $0.66 \pm 0.03 /22$ \\
\hline

\multirow{7}{*}{\rotatebox[origin=c]{90}{GSE41655}}
& \multirow{7}{*}{\rotatebox[origin=c]{90}{Colorectal}}
& \multirow{7}{*}{$33/15$}
& DE & $0.98 \pm 0.01$ \\*
& & & ReliefF & $0.99 \pm 0.01$ \\*
& & & mRMR & $0.98 \pm 0.01$ \\*
& & & LASSO & $0.99 \pm 0.01$ \\*
& & & ElasticNet & $0.99 \pm 0.01$ \\*
& & & BottomUp $l^2$ & $0.99 \pm 0.01 /13$ \\*
& & & TopDown $l^2$ & $0.73 \pm 0.02 /42$ \\
\hline

\multirow{7}{*}{\rotatebox[origin=c]{90}{GSE45666}}
& \multirow{7}{*}{\rotatebox[origin=c]{90}{Breast}}
& \multirow{7}{*}{$101/15$}
& DE & $0.98 \pm 0.01$ \\*
& & & ReliefF & $0.98 \pm 0.01$ \\*
& & & mRMR & $0.99 \pm 0.01$ \\*
& & & LASSO & $0.97 \pm 0.01$ \\*
& & & ElasticNet & $0.94 \pm 0.01$ \\*
& & & BottomUp $l^2$ & $0.98 \pm 0.01 /4$ \\*
& & & TopDown $l^2$ & $0.89 \pm 0.02 /60$ \\
\hline

\multirow{7}{*}{\rotatebox[origin=c]{90}{GSE53870}}
& \multirow{7}{*}{\rotatebox[origin=c]{90}{Bile Duct}}
& \multirow{7}{*}{$63/9$}
& DE & $0.71 \pm 0.03$ \\*
& & & ReliefF & $0.73 \pm 0.03$ \\*
& & & mRMR & $0.70 \pm 0.03$ \\*
& & & LASSO & $0.73 \pm 0.03$ \\*
& & & ElasticNet & $0.65 \pm 0.04$ \\*
& & & BottomUp $l^2$ & $0.66 \pm 0.04 / 15$ \\*
& & & TopDown $l^2$ & $0.73 \pm 0.03 / 67$ \\
\hline

\multirow{7}{*}{\rotatebox[origin=c]{90}{GSE54751}}
& \multirow{7}{*}{\rotatebox[origin=c]{90}{Liver}}
& \multirow{7}{*}{$10/10$}
& DE & $0.63 \pm 0.03$ \\*
& & & ReliefF & $0.63 \pm 0.03$ \\*
& & & mRMR & $0.71 \pm 0.03$ \\*
& & & LASSO & $0.64 \pm 0.03$ \\*
& & & ElasticNet & $0.64 \pm 0.03$ \\*
& & & BottomUp $l^2$ & $0.70 \pm 0.03 /7$ \\*
& & & TopDown $l^2$ & $0.65 \pm 0.03 /11$ \\
\hline

\multirow{7}{*}{\rotatebox[origin=c]{90}{GSE60978}}
& \multirow{7}{*}{\rotatebox[origin=c]{90}{Adenocarcinoma}}
& \multirow{7}{*}{$83/6$}
& DE & $0.81 \pm 0.03$ \\*
& & & ReliefF & $0.80 \pm 0.03$ \\*
& & & mRMR & $0.83 \pm 0.03$ \\*
& & & LASSO & $0.83 \pm 0.03$ \\*
& & & ElasticNet & $0.82 \pm 0.03$ \\*
& & & BottomUp $l^2$ & $0.83 \pm 0.03/20$ \\*
& & & TopDown $l^2$ & $0.59 \pm 0.02/34$ \\
\hline

\multirow{7}{*}{\rotatebox[origin=c]{90}{GSE76260}}
& \multirow{7}{*}{\rotatebox[origin=c]{90}{Prostate}}
& \multirow{7}{*}{$32/32$}
& DE & $0.79 \pm 0.02$ \\*
& & & ReliefF & $0.76 \pm 0.02$ \\*
& & & mRMR & $0.76 \pm 0.02$ \\*
& & & LASSO & $0.77 \pm 0.02$ \\*
& & & ElasticNet & $0.77 \pm 0.02$ \\*
& & & BottomUp $l^2$ & $0.76 \pm 0.02 /4$ \\*
& & & TopDown $l^2$ & $0.69 \pm 0.02 /22$ \\
\hline

\multirow{7}{*}{\rotatebox[origin=c]{90}{GSE102286}}
& \multirow{7}{*}{\rotatebox[origin=c]{90}{Lung}}
& \multirow{7}{*}{$91/88$}
& DE & $0.96 \pm 0.01$ \\*
& & & ReliefF & $0.96 \pm 0.02$ \\*
& & & mRMR & $0.97 \pm 0.01$ \\*
& & & LASSO & $0.98 \pm 0.01$ \\*
& & & ElasticNet & $0.97 \pm 0.01$ \\*
& & & BottomUp $l^2$ & $0.98 \pm 0.01 / 14$ \\*
& & & TopDown $l^2$ & $0.98 \pm 0.01 /23$ \\
\hline

\end{longtable}

\begin{table}[h!]
\centering
\begin{tabular}{|c|c|c|c|c|c|}
\hline
Study & DE & ReliefF & mRMR & LASSO & ElasticNet \\ \hline
GSE10694  & $57 \%$ & $57 \%$ & $50 \%$ & $43 \%$ &  $71 \%$\\
GSE25508  & $30 \%$ & $50 \%$ & $20 \%$ & $20 \%$ & $20 \%$ \\
GSE34535  & $9 \%$ & $9 \%$ & $9 \%$ & $91 \%$ & $18 \%$ \\
GSE34536  & $35 \%$  & $30 \%$ & $20 \%$ & $25 \%$ & $40 \%$ \\
GSE41655  & $77 \%$ & $69 \%$ & $54 \%$ & $31 \%$ & $54 \%$ \\
GSE45666  & $50 \%$ & $50 \%$ & $75 \%$ & $75 \%$ & $50 \%$ \\
GSE53870  & $40 \%$ & $53 \%$ & $27 \%$ & $53 \%$ & $47 \%$ \\
GSE54751  & $43 \%$ & $57 \%$ & $43 \%$ & $57 \%$ & $57 \%$ \\
GSE60978  & $55 \%$ & $65 \%$ & $45 \%$ & $65 \%$ & $65 \%$ \\
GSE76260  & $25 \%$ & $25 \%$ & $50 \%$ & $0 \%$ & $0 \%$ \\
GSE102286 & $57 \%$ & $71 \%$ & $64 \%$ & $43 \%$ & $64 \%$ \\ \hline
\end{tabular}
\caption{$\%$-similarity between Bottom-up $l^2$-selected panel and the panels chosen with DE, ReliefF, mRMR, LASSO and ElasticNet. }
\label{tab:procent}
\end{table}

\section{Discussion and Conclusion}\label{sec::Conclusions}
\noindent
This work developed and benchmarked a geometry-driven feature selection framework for miRNA-based cancer/control classification. The central idea is to select panels (rather than single miRNAs) by maximizing class separation in the original feature space indirectly through discrepancies between within-class and between-class interpoint-distance distributions. Two separation criteria, probability-based quantities and density-overlap, were paired with greedy bottom-up (forward inclusion) and top-down (backward elimination) search, with normal approximation estimators used to make repeated evaluation computationally feasible in high dimensions. \\
\noindent
Across 11 independent tissue-derived GEO studies (treated as separate classification tasks), the stabilized bottom-up procedure consistently produced compact panels while achieving mean AUCs comparable to widely used baselines (differential expression ranking, ReliefF, mRMR, LASSO, ElasticNet) under a strict repeated train-test evaluation where selection was performed inside training folds only. Because the classical comparators were size-matched to the bottom-up panels, these results compare predictive panel quality at a common dimensionality and do not claim that bottom-up yields smaller panels than the competing selectors under their native tuning procedures. In datasets with strong cancer/control signal, bottom-up matched near-ceiling performance with panels often in the ~10-15 miRNA range and, in some cases, even smaller panels without evident loss of discrimination. Panel overlap analyses further suggest that bottom-up selections are not merely re-discovering univariate DE hits-depending on the dataset, they can align closely with DE when marginal effects dominate, or resemble sparse linear selectors when joint structure appears more informative. For the smallest datasets (GSE34535 and GSE34536), predictive results should be interpreted in light of the fixed rank-deficient logistic fitting convention described in Section \ref{sec::classifiers}.\\
\noindent
In contrast, the present top-down configuration tended to retain substantially larger panels and showed weaker predictive performance in this benchmark, even after applying a stringent stability-selection filter. This behaviour is consistent with the nature of backward elimination: because the procedure starts from a large candidate set, it may retain features that contribute weakly or redundantly to the distance-based objective, thereby preserving geometric separation while not necessarily improving, and sometimes even weakening, downstream classification. Thus, the top-down findings document a limitation of the particular implementation evaluated here, without establishing that additional tuning would improve its classification performance.\\
\noindent
The current results support distance-distribution-based feature selection as a practical and interpretable approach, and they suggest several concrete directions for strengthening the methodology. First, the normal-approximation estimators were adopted primarily as a computationally convenient method that leverages a simple parametric form across dimensionalities. However, even in moderate or higher dimensions, the coordinate-wise contributions entering a transformed distance may be dependent because miRNA features can be correlated or cluster-structured. The normal approximation over features therefore requires assumptions on cross-feature dependence that are not verified here and may fail under strong latent clustering. Separately, the empirical interpoint distances used to estimate their distributions are dependent because individual observations enter multiple distance pairs. This second form of dependence does not concern the Gaussian approximation of a single transformed distance directly, but means that the empirical pairwise distances do not constitute an i.i.d. sample. In the present study, the normal proxy is therefore treated as an exploratory scoring heuristic rather than as a claim of exact calibration under correlated miRNA measurements. Consequently, it is natural to complement (or replace) the parametric proxy with nonparametric or resampling-based estimators that remain valid under broader dependence structures, at least in critical stages of the search (i.e., in low dimensions during bottom-up search). Second, we use a training-only candidate prefilter (top-250 features by differential expression) to keep the search computationally feasible, expanding or adapting this candidate set is an obvious next step to better accommodate signatures whose predictive value is predominantly joint rather than marginal. This restriction reflects the computational burden of repeatedly analysing 11 datasets over many train-test splits and is not part of the method itself, so the prefilter can be omitted when direct search over the full feature space is computationally feasible.  Third, we emphasize curated cancer/control tasks to enable controlled comparisons. Extending the evaluation to cross-study and multi-cohort settings will clarify how performance transfers under dataset shift in such datasets. Likewise, the simulations (see the Supplement) should be read as controlled diagnostics of the proposed heuristics, including the observed saturation of $\hat P_A$ under strong location shifts, rather than as an exhaustive validation across all signal and dependence structures. \
\noindent
In summary, distance-distribution objectives can yield compact, jointly informative miRNA panels with clear geometric interpretation, and the stabilized bottom-up procedure is a particularly promising default within the explored methods. Next steps include dependence-robust scoring in low and moderate dimensions and a closer study of the top-down elimination rule: in our experiments its current scoring functional underperforms, suggesting that an alternative criterion (or calibration thereof) is needed.

\bibliography{bibliography}
\bibliographystyle{plain}

\section{Supplement}

In this supplement we investigate, by means of simulations, the finite-sample behaviour of the bottom-up algorithm based on $\mathcal{P}_{\mathcal{A}}$ and the top-down algorithm based on $\mathcal{O}_{\mathcal{A}}$. More precisely, the bottom-up procedure starts from the empty set and, at each step, adds the feature whose inclusion produces the largest increase in the estimated objective $\widehat{\mathcal{P}}_{\mathcal{A}}$, whereas the top-down procedure starts from the full feature set and, at each step, removes the feature whose elimination produces the largest decrease in the estimated overlap $\widehat{\mathcal{O}}_{\mathcal{A}}$. In both cases, the search is terminated once the best available update fails to improve the corresponding criterion by at least a prescribed tolerance $\varepsilon$. In the present simulation study therefore, $\varepsilon$ is the only algorithm-specific tuning parameter under consideration.

The aim of this supplement is to examine these procedures under controlled settings in which the true relevant feature set is known, and to study how their performance depends on the underlying signal structure and on the choice of $\varepsilon$. To this end, we consider both location and scale models, examine the corresponding stability-selection versions of the algorithms, and investigate sensitivity with respect to the stopping parameter $\varepsilon$. In this way, the supplement complements the main text by isolating the algorithmic behaviour of the methods from the real-data application.

The simulation setup and technical details are given in Section \ref{sec::tech}. The simulation results for the location and scale models, including the stability-based variants and the $\varepsilon$-sensitivity analysis, are presented in the corresponding sections. 

\section{Simulation setup}\label{sec::tech}

\noindent
For both algorithms, the corresponding selection quantities are evaluated by the normal-approximation estimators introduced in Section \ref{sec::NormalApp}. The bottom-up algorithm is implemented using the estimator $\widehat{\mathcal{P}}_{\mathcal{A}}$, while the top-down algorithm is implemented using the estimator $\widehat{\mathcal{O}}_{\mathcal{A}}$.  For the computation of $\widehat{\mathcal{O}}_{\mathcal{A}}$, the overlap between the estimated mixture of the two within-cloud normal densities and the estimated between-cloud normal density is evaluated by one-dimensional numerical integration.  In both algorithms, the stopping parameter $\varepsilon$ is used as a tolerance for the minimal improvement required in each step of the greedy search.\\

\noindent
The simulation study consists of four parts. First, we consider a location model and then a scale model. In both cases, the basic bottom-up and top-down procedures are compared with standard featurewise testing procedures, namely uncorrected testing, Benjamini-Hochberg correction, Benjamini-Yekutieli correction and Bonferroni correction, as well as with the corresponding stability-selection versions of the two distance-based algorithms. Finally, for both location and scale problems, we investigate the sensitivity of the bottom-up and top-down procedures with respect to the stopping parameter $\varepsilon$.\\

\noindent
\textbf{Simulation setting.} In all simulations we consider $d=100$ independent features and define the set of relevant features by $F=\{86,\ldots,100\}$. Thus, the number of relevant features is $\#F=15$. Unless stated otherwise, the main location and scale experiments are based on $100$ Monte Carlo repetitions with sample size $n=50$ per group. The experiments examining the influence of the stopping parameter $\varepsilon$ are based on $100$ Monte Carlo repetitions with sample sizes $n \in \{50,100\}$ per group.\\

\noindent
\textbf{Location problems.} Our simulated datasets in the location case consist of two groups of $n$ independent random vectors in $\mathbb{R}^{100}$. In the first group, for $i \in \{1,\ldots,n\}$, all coordinates follow the standard normal distribution, i.e.\ for any feature $j \in \{1,\ldots,100\}$ $$X_i^{(j)} \sim \mathcal{N}(0,1).$$ The second group is such that $$Y_i^{(j)} \sim \mathcal{N}(0,1)$$ for $j \in \{1,\ldots,85\}$ and $$Y_i^{(j)} \sim \mathcal{N}(\Delta\mu,1)$$ for $j \in \{86,\ldots,100\}$. The two groups differ only through a location shift on the relevant features. In the main location experiment we consider $\Delta\mu \in \{0,0.5,1,3,5\}$, where $\Delta\mu=0$ corresponds to the null model.\\

\noindent
\textbf{Scale problems.} In the scale experiments, the first group is generated in the same way as above, i.e.\ for $i \in \{1,\ldots,n\}$ and any feature $j \in \{1,\ldots,100\}$ $$X_i^{(j)} \sim \mathcal{N}(0,1).$$ The second group is such that $$Y_i^{(j)} \sim \mathcal{N}(0,1)$$ for $j \in \{1,\ldots,85\}$ and $$Y_i^{(j)} \sim \mathcal{N}(0,\sigma_Y^2)$$ for $j \in \{86,\ldots,100\}$. Thus, in this setting the two groups have the same means and differ only in scale on the relevant features. In the main scale experiment we consider $\sigma_Y^2 \in \{0.9,0.8,0.7,0.6\}$. In the corresponding $\varepsilon$-experiment we additionally include the null case $\sigma_Y^2=1$.\\

\noindent
\textbf{Stability selection.} In the location and scale experiments we additionally examine stability-selection versions of both algorithms. In these simulations, each stability procedure is based on $B=200$ subsamples, the subsampling fraction is $0.7$, and the selection threshold is set to $0.5$.\\

\noindent
\textbf{Stopping-parameter experiments.} In the experiments examining the influence of the stopping parameter, the bottom-up and top-down algorithms are run for $n \in \{50,100\}$. For the location problem, we consider $\Delta\mu \in \{0,0.5,1,3,5\}$ and $\varepsilon \in \{0,10^{-5},10^{-4},2\cdot 10^{-4},5\cdot 10^{-4},10^{-3},2\cdot 10^{-3},5\cdot 10^{-3},10^{-2}\}$. For the scale problem, we consider $\sigma_Y^2 \in \{1,0.9,0.8,0.7,0.6\}$ and $\varepsilon \in \{0,10^{-12},10^{-10},10^{-8},10^{-6},10^{-5},10^{-4},10^{-3},10^{-2}\}$. These experiments are used to assess the sensitivity of the selected panels and of the corresponding performance measures with respect to the stopping rule.

\subsection{Performance measures for feature selection}

Let $F \subseteq \{1,\ldots,d\}$ denote the set of truly relevant features and let $A \subseteq \{1,\ldots,d\}$ denote the feature set selected by a given method. The performance of the selected feature set $A$ relative to $F$ is assessed by the following quantities.

\noindent
\textbf{Accuracy.}
The accuracy is the proportion of selected features that are truly relevant. We define
\begin{equation}
\operatorname{Acc}(A,F)
=
\begin{cases}
\dfrac{\#(A \cap F)}{\#A}, & \text{if } \#A>0,\\[1ex]
1, & \text{if } A=\varnothing.
\end{cases}
\end{equation}

\noindent
\textbf{Completeness.}
The completeness is the proportion of truly relevant features that are selected. For $\#F>0$, we define
\begin{equation}
\operatorname{Comp}(A,F)
=
\dfrac{\#(A \cap F)}{\#F}.
\end{equation}
Under the null hypothesis, i.e.\ for $F=\varnothing$, this quantity is replaced by the number of false positives,
\begin{equation}
\#\operatorname{FP}(A,F)=\#(A \setminus F)=\#A.
\end{equation}

\noindent
\textbf{Exact support recovery.}
The exact support recovery indicates whether the selected feature set coincides with the true relevant feature set. We define
\begin{equation}
\operatorname{ESR}(A,F)=\I\{A=F\}.
\end{equation}

\noindent
\textbf{Selected panel size.}
The selected panel size is the cardinality of the selected feature set. We define
\begin{equation}
\operatorname{Size}(A)=\#A.
\end{equation}

\noindent
\textbf{Jaccard similarity.}
The Jaccard similarity measures the overlap between the selected feature set and the true relevant feature set relative to their union. We define
\begin{equation}
\operatorname{Jac}(A,F)
=
\begin{cases}
\dfrac{\#(A \cap F)}{\#(A \cup F)}, & \text{if } A \cup F \neq \varnothing,\\[1ex]
1, & \text{if } A=F=\varnothing.
\end{cases}
\end{equation}

\noindent
\textbf{False-positive indicator.}
The false-positive indicator records whether at least one irrelevant feature has been selected. We define
\begin{equation}
\operatorname{FP}(A,F)=\I\{A \setminus F \neq \varnothing\}.
\end{equation}
The probability of selecting at least one false positive is estimated by the empirical mean of $\operatorname{FP}(A,F)$ over the Monte Carlo repetitions.

For the non-null simulation settings introduced above, $F=\{86,\ldots,100\}$ and $\#F=15$. Under the null configurations, $F=\varnothing$.

\section{Simulation results} \label{sec::BasicAlgorithms}

\subsection{Location model}

As a first simulation setting, we consider the location model introduced in Section \ref{sec::tech}. In this setting, the two groups differ only through location shifts on the relevant features, while all coordinates are Gaussian and have the same variance. It is therefore natural to benchmark the distance-based procedures against featurewise two-sample $t$-tests. More precisely, for each potential feature $j\in\{1,\ldots,100\}$ we consider the testing problem
\begin{align*}
    H_{0;j}:\mu_{X,j}=\mu_{Y,j}\quad\text{vs.}\quad H_{1;j}:\mu_{X,j}\neq\mu_{Y,j},
\end{align*}
based on the observations $X_1^{(j)},\ldots,X_n^{(j)}$ and $Y_1^{(j)},\ldots,Y_n^{(j)}$, and compute the corresponding two-sided $p$-values from the standard two-sample $t$-test. From these $p$-values we construct four benchmark panels: uncorrected testing at the $5\%$ level, Benjamini--Hochberg correction, Benjamini--Yekutieli correction and Bonferroni correction. These four procedures provide a natural range of featurewise benchmarks, from uncorrected screening to increasingly stringent multiplicity-adjusted selection rules. In addition, we compare the basic bottom-up and top-down procedures with their stability-selection versions. The corresponding simulation results are reported in Table \ref{tbl::LocationMain}.

\begin{figure}[p]
    \centering
    \includegraphics[width=\textwidth]{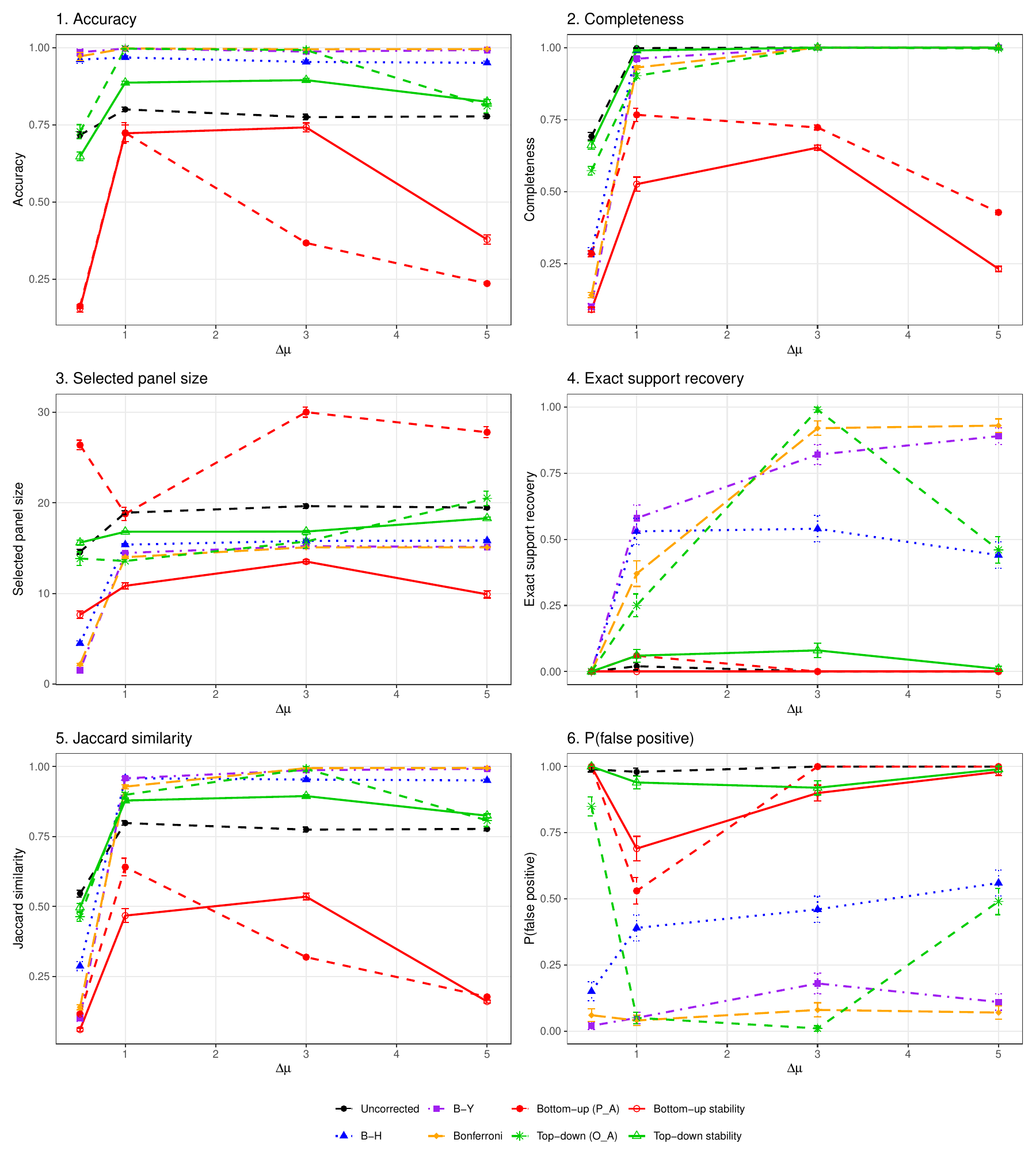}
    \caption{Performance measures in the location model for the featurewise benchmark procedures, the two distance-based algorithms, and their stability-selection versions. The six panels show Accuracy, Completeness, Selected panel size, Exact support recovery, Jaccard similarity, and $\Prob(\text{false positive})$ as functions of the signal strength $\Delta\mu$. Points represent empirical means over the Monte Carlo repetitions and the error bars indicate the corresponding standard errors.}
    \label{fig::LocationMetrics}
\end{figure}

\begin{table}[p]\small
\centering
\resizebox{\textwidth}{!}{%
\begin{tabular}{|l|l|c|c|c|c|}
\hline
\textbf{Method} & \textbf{Performance} & \textbf{$\Delta\mu=0.5$} & \textbf{$\Delta\mu=1$} & \textbf{$\Delta\mu=3$} & \textbf{$\Delta\mu=5$} \\
\hline
Uncorrected & Accuracy & $0.717 \pm 0.010$ & $0.800 \pm 0.008$ & $0.775 \pm 0.009$ & $0.777 \pm 0.007$ \\
 & Completeness & $0.692 \pm 0.013$ & $0.998 \pm 0.001$ & $1 \pm 0$ & $1 \pm 0$ \\
 & Selected panel size & $14.590 \pm 0.261$ & $18.910 \pm 0.194$ & $19.640 \pm 0.242$ & $19.470 \pm 0.186$ \\
 & Exact support recovery & $0 \pm 0$ & $0.020 \pm 0.014$ & $0 \pm 0$ & $0 \pm 0$ \\
 & Jaccard similarity & $0.546 \pm 0.012$ & $0.798 \pm 0.008$ & $0.775 \pm 0.009$ & $0.777 \pm 0.007$ \\
 & $P(\text{false positive})$ & $0.990 \pm 0.010$ & $0.980 \pm 0.014$ & $1 \pm 0$ & $1 \pm 0$ \\
\hline
B-H & Accuracy & $0.961 \pm 0.013$ & $0.968 \pm 0.005$ & $0.954 \pm 0.006$ & $0.951 \pm 0.005$ \\
 & Completeness & $0.290 \pm 0.016$ & $0.990 \pm 0.003$ & $1 \pm 0$ & $1 \pm 0$ \\
 & Selected panel size & $4.500 \pm 0.243$ & $15.380 \pm 0.091$ & $15.800 \pm 0.111$ & $15.830 \pm 0.093$ \\
 & Exact support recovery & $0 \pm 0$ & $0.530 \pm 0.050$ & $0.540 \pm 0.050$ & $0.440 \pm 0.050$ \\
 & Jaccard similarity & $0.287 \pm 0.016$ & $0.959 \pm 0.005$ & $0.954 \pm 0.006$ & $0.951 \pm 0.005$ \\
 & $P(\text{false positive})$ & $0.150 \pm 0.036$ & $0.390 \pm 0.049$ & $0.460 \pm 0.050$ & $0.560 \pm 0.050$ \\
\hline
B-Y & Accuracy & $0.985 \pm 0.011$ & $0.997 \pm 0.001$ & $0.987 \pm 0.003$ & $0.992 \pm 0.002$ \\
 & Completeness & $0.101 \pm 0.010$ & $0.961 \pm 0.006$ & $1 \pm 0$ & $1 \pm 0$ \\
 & Selected panel size & $1.530 \pm 0.152$ & $14.470 \pm 0.094$ & $15.210 \pm 0.048$ & $15.130 \pm 0.042$ \\
 & Exact support recovery & $0 \pm 0$ & $0.580 \pm 0.049$ & $0.820 \pm 0.038$ & $0.890 \pm 0.031$ \\
 & Jaccard similarity & $0.101 \pm 0.010$ & $0.958 \pm 0.006$ & $0.987 \pm 0.003$ & $0.992 \pm 0.002$ \\
 & $P(\text{false positive})$ & $0.020 \pm 0.014$ & $0.050 \pm 0.022$ & $0.180 \pm 0.038$ & $0.110 \pm 0.031$ \\
\hline
Bonferroni & Accuracy & $0.972 \pm 0.013$ & $0.997 \pm 0.001$ & $0.994 \pm 0.002$ & $0.995 \pm 0.002$ \\
 & Completeness & $0.141 \pm 0.009$ & $0.931 \pm 0.007$ & $1 \pm 0$ & $1 \pm 0$ \\
 & Selected panel size & $2.170 \pm 0.132$ & $14 \pm 0.110$ & $15.090 \pm 0.032$ & $15.080 \pm 0.031$ \\
 & Exact support recovery & $0 \pm 0$ & $0.370 \pm 0.048$ & $0.920 \pm 0.027$ & $0.930 \pm 0.026$ \\
 & Jaccard similarity & $0.140 \pm 0.009$ & $0.928 \pm 0.007$ & $0.994 \pm 0.002$ & $0.995 \pm 0.002$ \\
 & $P(\text{false positive})$ & $0.060 \pm 0.024$ & $0.040 \pm 0.020$ & $0.080 \pm 0.027$ & $0.070 \pm 0.026$ \\
\hline
Bottom-up $(\mathcal{P}_{\mathcal{A}})$ & Accuracy & $0.163 \pm 0.006$ & $0.724 \pm 0.034$ & $0.367 \pm 0.004$ & $0.236 \pm 0.003$ \\
 & Completeness & $0.284 \pm 0.011$ & $0.767 \pm 0.023$ & $0.723 \pm 0.008$ & $0.428 \pm 0.007$ \\
 & Selected panel size & $26.380 \pm 0.537$ & $18.780 \pm 0.735$ & $30.010 \pm 0.560$ & $27.790 \pm 0.600$ \\
 & Exact support recovery & $0 \pm 0$ & $0.060 \pm 0.024$ & $0 \pm 0$ & $0 \pm 0$ \\
 & Jaccard similarity & $0.116 \pm 0.005$ & $0.641 \pm 0.032$ & $0.319 \pm 0.003$ & $0.177 \pm 0.002$ \\
 & $P(\text{false positive})$ & $1 \pm 0$ & $0.530 \pm 0.050$ & $1 \pm 0$ & $1 \pm 0$ \\
\hline
Top-down $(\mathcal{O}_{\mathcal{A}})$ & Accuracy & $0.728 \pm 0.023$ & $0.997 \pm 0.001$ & $0.992 \pm 0.008$ & $0.811 \pm 0.022$ \\
 & Completeness & $0.573 \pm 0.016$ & $0.902 \pm 0.008$ & $1 \pm 0$ & $0.997 \pm 0.001$ \\
 & Selected panel size & $13.850 \pm 0.739$ & $13.580 \pm 0.130$ & $15.730 \pm 0.730$ & $20.510 \pm 0.791$ \\
 & Exact support recovery & $0 \pm 0$ & $0.250 \pm 0.044$ & $0.990 \pm 0.010$ & $0.460 \pm 0.050$ \\
 & Jaccard similarity & $0.463 \pm 0.016$ & $0.899 \pm 0.008$ & $0.992 \pm 0.008$ & $0.808 \pm 0.022$ \\
 & $P(\text{false positive})$ & $0.850 \pm 0.036$ & $0.050 \pm 0.022$ & $0.010 \pm 0.010$ & $0.490 \pm 0.050$ \\
\hline
Bottom-up stability & Accuracy & $0.156 \pm 0.012$ & $0.722 \pm 0.027$ & $0.742 \pm 0.014$ & $0.378 \pm 0.015$ \\
 & Completeness & $0.091 \pm 0.009$ & $0.526 \pm 0.024$ & $0.653 \pm 0.009$ & $0.232 \pm 0.009$ \\
 & Selected panel size & $7.640 \pm 0.415$ & $10.840 \pm 0.342$ & $13.520 \pm 0.227$ & $9.900 \pm 0.404$ \\
 & Exact support recovery & $0 \pm 0$ & $0 \pm 0$ & $0 \pm 0$ & $0 \pm 0$ \\
 & Jaccard similarity & $0.060 \pm 0.005$ & $0.468 \pm 0.025$ & $0.535 \pm 0.012$ & $0.161 \pm 0.006$ \\
 & $P(\text{false positive})$ & $1 \pm 0$ & $0.690 \pm 0.046$ & $0.900 \pm 0.030$ & $0.980 \pm 0.014$ \\
\hline
Top-down stability & Accuracy & $0.647 \pm 0.014$ & $0.886 \pm 0.005$ & $0.895 \pm 0.005$ & $0.825 \pm 0.006$ \\
 & Completeness & $0.661 \pm 0.015$ & $0.990 \pm 0.002$ & $1 \pm 0$ & $1 \pm 0$ \\
 & Selected panel size & $15.610 \pm 0.267$ & $16.810 \pm 0.101$ & $16.830 \pm 0.104$ & $18.300 \pm 0.144$ \\
 & Exact support recovery & $0 \pm 0$ & $0.060 \pm 0.024$ & $0.080 \pm 0.027$ & $0.010 \pm 0.010$ \\
 & Jaccard similarity & $0.497 \pm 0.014$ & $0.879 \pm 0.006$ & $0.895 \pm 0.005$ & $0.825 \pm 0.006$ \\
 & $P(\text{false positive})$ & $1 \pm 0$ & $0.940 \pm 0.024$ & $0.920 \pm 0.027$ & $0.990 \pm 0.010$ \\
\hline
\end{tabular}%
}
\caption{Performance of the featurewise benchmark procedures, the two distance-based algorithms and their stability-selection versions in the location model. For each method and each value of $\Delta\mu$, the table reports empirical means and standard errors over $100$ Monte Carlo repetitions for Accuracy, Completeness, Selected panel size, Exact support recovery, Jaccard similarity and $\Prob(\text{false positive})$. The sample size is $n=50$ per group.}
\label{tbl::LocationMain}
\end{table}

\subsection{Scale model}

The second simulation setting is given by the scale model introduced in Section \ref{sec::tech}. In this model, the two groups have identical means, and the difference between them is induced exclusively by changes in variance on the relevant features. In contrast to the location experiment, the signal is not reflected in marginal mean shifts, but only in differences in dispersion. For this reason, the natural featurewise benchmark is provided by tests for equality of variances. More precisely, for each potential feature $j\in\{1,\ldots,100\}$ we consider the testing problem
\begin{align*}
    H_{0;j}:\sigma_{X,j}^2=\sigma_{Y,j}^2\quad\text{vs.}\quad H_{1;j}:\sigma_{X,j}^2\neq\sigma_{Y,j}^2,
\end{align*}
based on the observations $X_1^{(j)},\ldots,X_n^{(j)}$ and $Y_1^{(j)},\ldots,Y_n^{(j)}$, and compute the corresponding two-sided $p$-values from the standard two-sample $F$-test. These $p$-values are then used to construct four benchmark panels, namely uncorrected testing at the $5\%$ level, Benjamini--Hochberg correction, Benjamini--Yekutieli correction and Bonferroni correction. The resulting benchmark procedures are compared with the bottom-up and top-down distance-based algorithms, as well as with their stability-selection versions. The corresponding results are reported in Table \ref{tbl::ScaleMain}.

\begin{figure}[p]
    \centering
    \includegraphics[width=\textwidth]{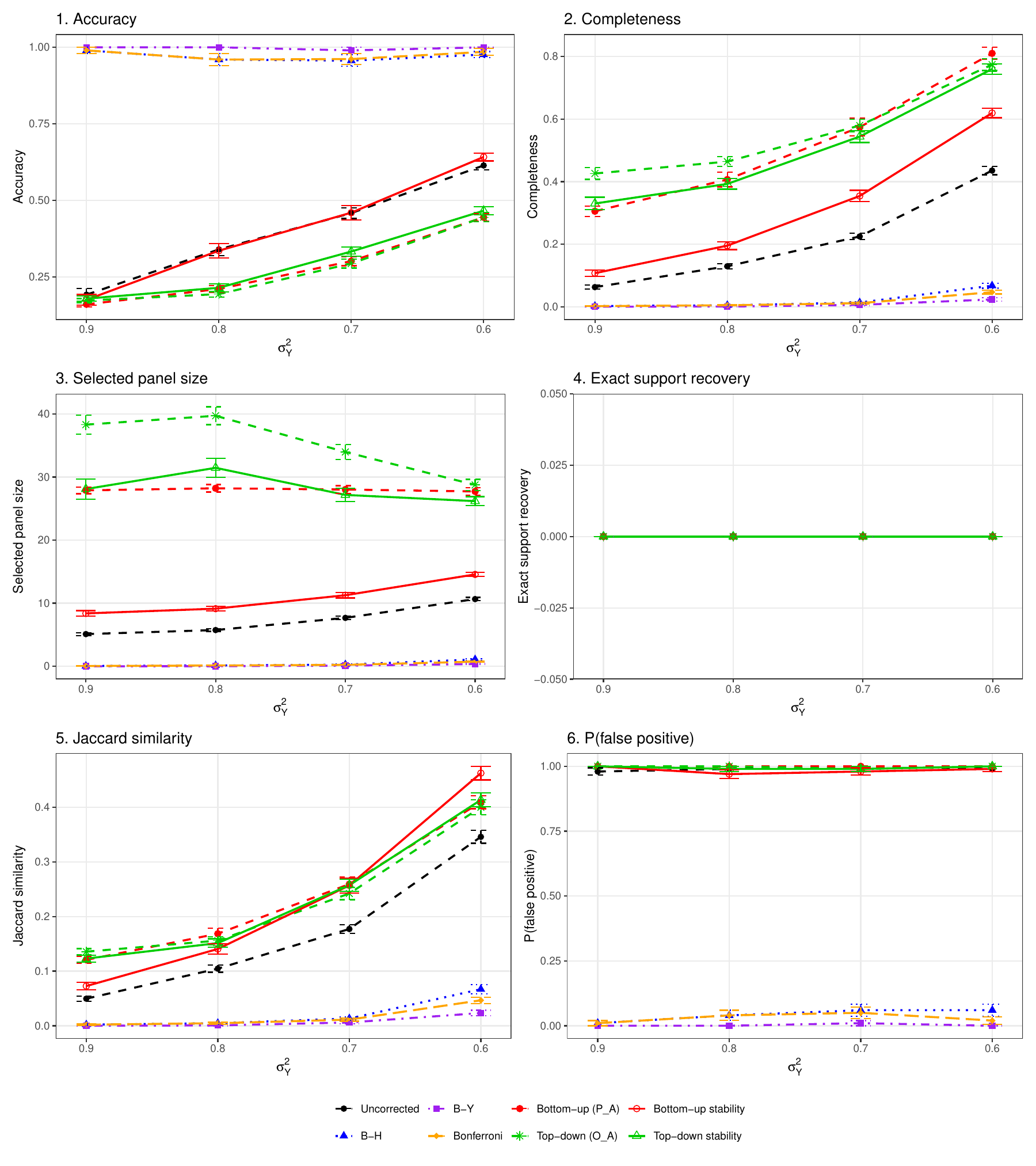}
    \caption{Performance measures in the scale model for the featurewise benchmark procedures, the two distance-based algorithms, and their stability-selection versions. The six panels show Accuracy, Completeness, Selected panel size, Exact support recovery, Jaccard similarity, and $P(\text{false positive})$ as functions of the variance parameter $\sigma_Y^2$. Points represent empirical means over the Monte Carlo repetitions and the error bars indicate the corresponding standard errors.}
    \label{fig::ScaleMetrics}
\end{figure}

\begin{table}[p]\small
\centering
\resizebox{\textwidth}{!}{%
\begin{tabular}{|l|l|c|c|c|c|}
\hline
\textbf{Method} & \textbf{Performance} & \textbf{$\sigma_Y^2=0.9$} & \textbf{$\sigma_Y^2=0.8$} & \textbf{$\sigma_Y^2=0.7$} & \textbf{$\sigma_Y^2=0.6$} \\
\hline
Uncorrected & Accuracy & $0.192 \pm 0.021$ & $0.340 \pm 0.020$ & $0.459 \pm 0.018$ & $0.614 \pm 0.014$ \\
 & Completeness & $0.063 \pm 0.006$ & $0.129 \pm 0.008$ & $0.225 \pm 0.010$ & $0.435 \pm 0.014$ \\
 & Selected panel size & $5.100 \pm 0.224$ & $5.740 \pm 0.203$ & $7.670 \pm 0.261$ & $10.650 \pm 0.261$ \\
 & Exact support recovery & $0 \pm 0$ & $0 \pm 0$ & $0 \pm 0$ & $0 \pm 0$ \\
 & Jaccard similarity & $0.050 \pm 0.005$ & $0.105 \pm 0.007$ & $0.177 \pm 0.008$ & $0.346 \pm 0.012$ \\
 & $P(\text{false positive})$ & $0.980 \pm 0.014$ & $0.990 \pm 0.010$ & $1 \pm 0$ & $0.990 \pm 0.010$ \\
\hline
B-H & Accuracy & $0.990 \pm 0.010$ & $0.960 \pm 0.020$ & $0.957 \pm 0.019$ & $0.976 \pm 0.010$ \\
 & Completeness & $0.002 \pm 0.001$ & $0.005 \pm 0.002$ & $0.013 \pm 0.003$ & $0.067 \pm 0.008$ \\
 & Selected panel size & $0.040 \pm 0.020$ & $0.120 \pm 0.036$ & $0.260 \pm 0.061$ & $1.070 \pm 0.128$ \\
 & Exact support recovery & $0 \pm 0$ & $0 \pm 0$ & $0 \pm 0$ & $0 \pm 0$ \\
 & Jaccard similarity & $0.002 \pm 0.001$ & $0.005 \pm 0.002$ & $0.013 \pm 0.003$ & $0.067 \pm 0.008$ \\
 & $P(\text{false positive})$ & $0.010 \pm 0.010$ & $0.040 \pm 0.020$ & $0.060 \pm 0.024$ & $0.060 \pm 0.024$ \\
\hline
B-Y & Accuracy & $1 \pm 0$ & $1 \pm 0$ & $0.990 \pm 0.010$ & $1 \pm 0$ \\
 & Completeness & $0 \pm 0$ & $0.001 \pm 0.001$ & $0.006 \pm 0.002$ & $0.023 \pm 0.005$ \\
 & Selected panel size & $0 \pm 0$ & $0.010 \pm 0.010$ & $0.100 \pm 0.033$ & $0.350 \pm 0.076$ \\
 & Exact support recovery & $0 \pm 0$ & $0 \pm 0$ & $0 \pm 0$ & $0 \pm 0$ \\
 & Jaccard similarity & $0 \pm 0$ & $0.001 \pm 0.001$ & $0.006 \pm 0.002$ & $0.023 \pm 0.005$ \\
 & $P(\text{false positive})$ & $0 \pm 0$ & $0 \pm 0$ & $0.010 \pm 0.010$ & $0 \pm 0$ \\
\hline
Bonferroni & Accuracy & $0.990 \pm 0.010$ & $0.960 \pm 0.020$ & $0.962 \pm 0.018$ & $0.985 \pm 0.011$ \\
 & Completeness & $0.002 \pm 0.001$ & $0.005 \pm 0.002$ & $0.011 \pm 0.003$ & $0.047 \pm 0.006$ \\
 & Selected panel size & $0.040 \pm 0.020$ & $0.120 \pm 0.036$ & $0.220 \pm 0.052$ & $0.720 \pm 0.088$ \\
 & Exact support recovery & $0 \pm 0$ & $0 \pm 0$ & $0 \pm 0$ & $0 \pm 0$ \\
 & Jaccard similarity & $0.002 \pm 0.001$ & $0.005 \pm 0.002$ & $0.011 \pm 0.003$ & $0.047 \pm 0.006$ \\
 & $P(\text{false positive})$ & $0.010 \pm 0.010$ & $0.040 \pm 0.020$ & $0.050 \pm 0.022$ & $0.020 \pm 0.014$ \\
\hline
Bottom-up $(\mathcal{P}_{\mathcal{A}})$ & Accuracy & $0.161 \pm 0.008$ & $0.211 \pm 0.012$ & $0.302 \pm 0.015$ & $0.445 \pm 0.013$ \\
 & Completeness & $0.305 \pm 0.017$ & $0.407 \pm 0.023$ & $0.574 \pm 0.028$ & $0.810 \pm 0.019$ \\
 & Selected panel size & $27.890 \pm 0.530$ & $28.220 \pm 0.585$ & $28.020 \pm 0.604$ & $27.720 \pm 0.597$ \\
 & Exact support recovery & $0 \pm 0$ & $0 \pm 0$ & $0 \pm 0$ & $0 \pm 0$ \\
 & Jaccard similarity & $0.121 \pm 0.007$ & $0.168 \pm 0.010$ & $0.259 \pm 0.013$ & $0.409 \pm 0.012$ \\
 & $P(\text{false positive})$ & $1 \pm 0$ & $1 \pm 0$ & $1 \pm 0$ & $1 \pm 0$ \\
\hline
Top-down $(\mathcal{O}_{\mathcal{A}})$ & Accuracy & $0.173 \pm 0.006$ & $0.194 \pm 0.009$ & $0.294 \pm 0.015$ & $0.445 \pm 0.015$ \\
 & Completeness & $0.426 \pm 0.019$ & $0.464 \pm 0.016$ & $0.579 \pm 0.020$ & $0.774 \pm 0.019$ \\
 & Selected panel size & $38.310 \pm 1.523$ & $39.720 \pm 1.415$ & $33.980 \pm 1.182$ & $28.750 \pm 0.895$ \\
 & Exact support recovery & $0 \pm 0$ & $0 \pm 0$ & $0 \pm 0$ & $0 \pm 0$ \\
 & Jaccard similarity & $0.136 \pm 0.006$ & $0.156 \pm 0.007$ & $0.242 \pm 0.011$ & $0.400 \pm 0.014$ \\
 & $P(\text{false positive})$ & $1 \pm 0$ & $1 \pm 0$ & $0.990 \pm 0.010$ & $1 \pm 0$ \\
\hline
Bottom-up stability & Accuracy & $0.176 \pm 0.017$ & $0.336 \pm 0.024$ & $0.460 \pm 0.023$ & $0.642 \pm 0.013$ \\
 & Completeness & $0.107 \pm 0.010$ & $0.195 \pm 0.013$ & $0.354 \pm 0.018$ & $0.619 \pm 0.015$ \\
 & Selected panel size & $8.380 \pm 0.431$ & $9.130 \pm 0.386$ & $11.260 \pm 0.426$ & $14.560 \pm 0.305$ \\
 & Exact support recovery & $0 \pm 0$ & $0 \pm 0$ & $0 \pm 0$ & $0 \pm 0$ \\
 & Jaccard similarity & $0.073 \pm 0.007$ & $0.141 \pm 0.009$ & $0.257 \pm 0.014$ & $0.463 \pm 0.012$ \\
 & $P(\text{false positive})$ & $1 \pm 0$ & $0.970 \pm 0.017$ & $0.980 \pm 0.014$ & $0.990 \pm 0.010$ \\
\hline
Top-down stability & Accuracy & $0.179 \pm 0.009$ & $0.215 \pm 0.013$ & $0.333 \pm 0.015$ & $0.467 \pm 0.014$ \\
 & Completeness & $0.330 \pm 0.020$ & $0.393 \pm 0.017$ & $0.544 \pm 0.019$ & $0.760 \pm 0.016$ \\
 & Selected panel size & $28.100 \pm 1.580$ & $31.460 \pm 1.510$ & $27.170 \pm 1.030$ & $26.180 \pm 0.719$ \\
 & Exact support recovery & $0 \pm 0$ & $0 \pm 0$ & $0 \pm 0$ & $0 \pm 0$ \\
 & Jaccard similarity & $0.123 \pm 0.006$ & $0.151 \pm 0.008$ & $0.257 \pm 0.011$ & $0.413 \pm 0.013$ \\
 & $P(\text{false positive})$ & $1 \pm 0$ & $0.990 \pm 0.010$ & $0.990 \pm 0.010$ & $1 \pm 0$ \\
\hline
\end{tabular}%
}
\caption{Performance of the featurewise benchmark procedures, the two distance-based algorithms and their stability-selection versions in the scale model. For each method and each value of $\sigma_Y^2$, the table reports empirical means and standard errors over $100$ Monte Carlo repetitions for Accuracy, Completeness, Selected panel size, Exact support recovery, Jaccard similarity and $P(\text{false positive})$. The sample size is $n=50$ per group.}
\label{tbl::ScaleMain}
\end{table}

\subsection{Sensitivity with respect to $\varepsilon$ in the location model}

We next examine the effect of the stopping parameter $\varepsilon$ in the location model. The purpose of this experiment is not to compare the proposed procedures with featurewise benchmarks, but to study how the internal stopping rule affects the behaviour of the bottom-up and top-down algorithms themselves. More precisely, for each sample size $n \in \{50,100\}$ and each signal strength $\Delta\mu \in \{0,0.5,1,3,5\}$, both algorithms are run over the grid of values of $\varepsilon$ specified in Section \ref{sec::tech}. Since the stopping parameter acts directly on the continuation of the greedy search, its effect is reflected most clearly in the size of the selected panel and in the balance between recovery of relevant features and inclusion of irrelevant ones. For this reason, the graphical summary below focuses on three quantities: Jaccard similarity, selected panel size, and $\Prob(\text{false positive})$.

\begin{figure}[p]
    \centering
    \includegraphics[width=\textwidth]{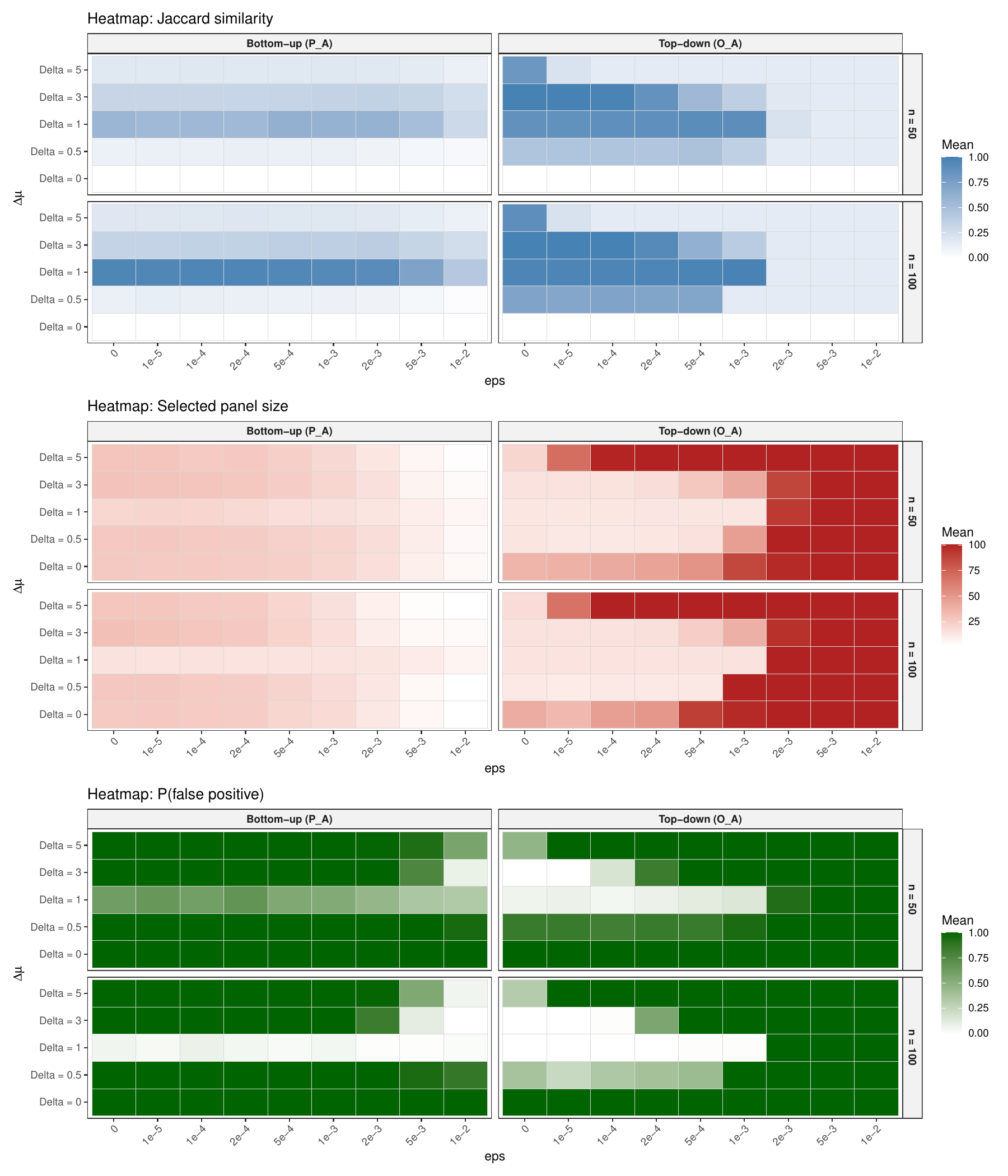}
    \caption{Heatmaps for the $\varepsilon$-sensitivity experiment in the location model. The rows correspond to $n=50$ and $n=100$, the columns to the bottom-up and top-down algorithms, and the horizontal axis to the stopping parameter $\varepsilon$. Shown are the empirical means of Jaccard similarity, selected panel size, and $P(\text{false positive})$ over the Monte Carlo repetitions, for signal strengths $\Delta\mu \in \{0,0.5,1,3,5\}$.}
    \label{fig::EpsLocationHeatmaps}
\end{figure}

Figure \ref{fig::EpsLocationHeatmaps} shows that both procedures are clearly sensitive to the choice of $\varepsilon$, but in distinctly different ways. For the bottom-up algorithm, increasing $\varepsilon$ leads, as expected, to earlier termination and therefore to a systematic reduction in panel size. This effect is already visible under the null, where the average number of selected features decreases from about $27$ to below $5$ for $n=50$, and to below $2$ for $n=100$. In the non-null hypothesis cases, however, a larger value of $\varepsilon$ does not have a uniform effect on performance. For moderate signals, such as $\Delta\mu=1$, the method performs best for small to intermediate values of $\varepsilon$, whereas overly large values truncate the search too early and substantially reduce Jaccard similarity. By contrast, for stronger signals, such as $\Delta\mu=3$ or $\Delta\mu=5$, larger values of $\varepsilon$ can be beneficial, since they suppress the inclusion of many irrelevant features and markedly reduce $\Prob(\text{false positive})$.

The behaviour of the top-down algorithm is more abrupt. For small values of $\varepsilon$, the method can perform very well in some signal regimes; for example, for $\Delta\mu=3$ and $\Delta\mu=5$ it achieves essentially perfect recovery when $\varepsilon$ is zero or very close to zero. However, once $\varepsilon$ exceeds a problem-dependent threshold, the algorithm often fails to remove enough features and the selected panel rapidly degenerates toward the full feature set. This is particularly evident in the heatmaps for selected panel size and $\Prob(\text{false positive})$, where large regions corresponding to moderate and large values of $\varepsilon$ are dominated by panels of size close to $100$ and false-positive probabilities close to one. The threshold at which this deterioration occurs depends strongly on both the signal strength and the sample size: for $\Delta\mu=1$ the transition occurs much later than for $\Delta\mu=3$ or $\Delta\mu=5$, while increasing the sample size to $n=100$ improves stability only in a limited range of small values of $\varepsilon$.

The simulation results show that $\varepsilon$ is a genuinely problem-dependent tuning parameter. There is no single value that is uniformly satisfactory across all signal regimes. Small values preserve the possibility of accurate recovery, especially for the top-down procedure, but may lead to unnecessarily large panels and high false-positive rates in other settings. Larger values can regularize the bottom-up search and substantially reduce false positives, but may also terminate the procedure prematurely or cause the top-down algorithm to retain almost the entire feature set. This confirms that both algorithms are sensitive to the stopping rule and that the choice of $\varepsilon$ must be calibrated to the problem at hand.

\subsection{Sensitivity with respect to $\varepsilon$ in the scale model}

\begin{figure}[p]
    \centering
    \includegraphics[width=\textwidth]{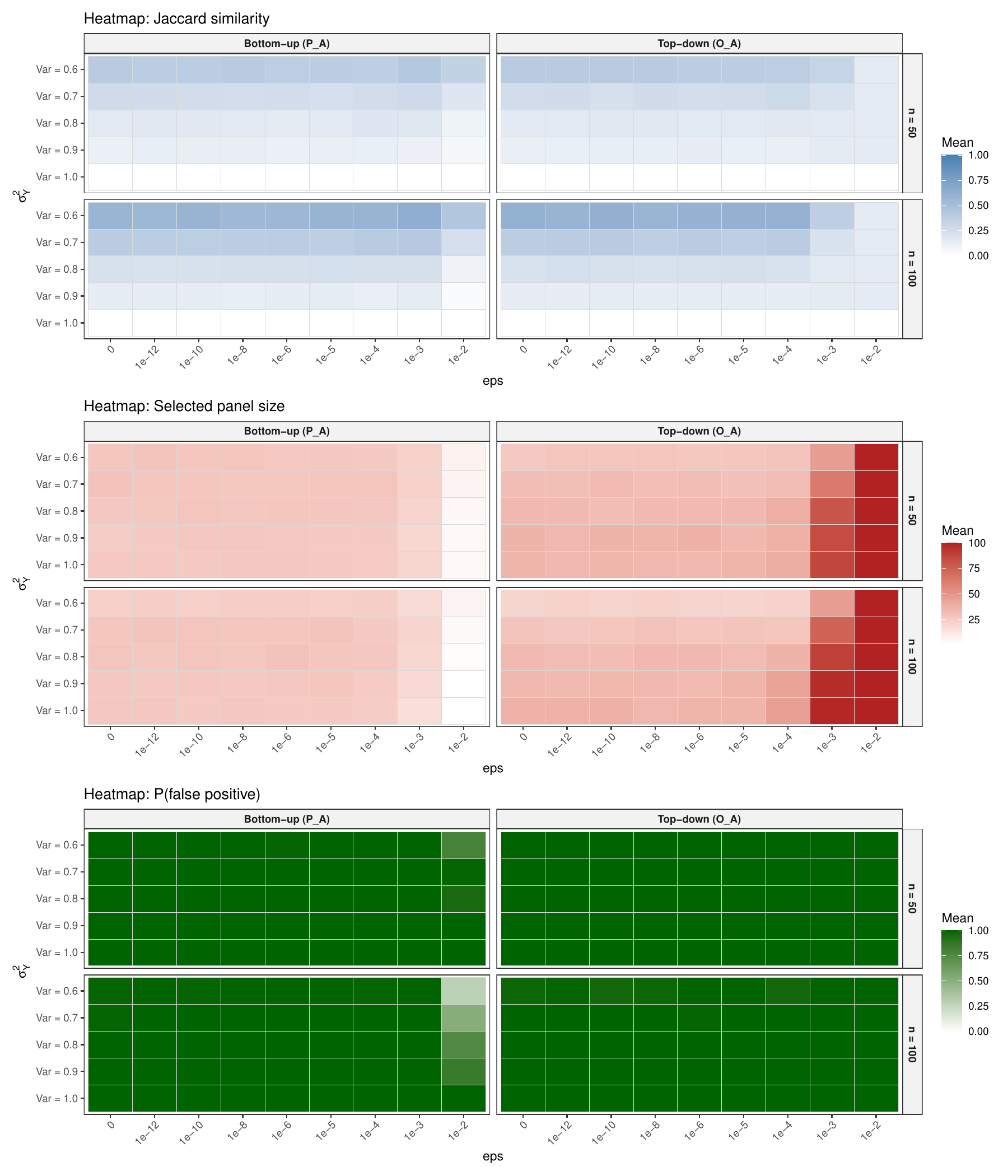}
    \caption{Heatmaps for the $\varepsilon$-sensitivity experiment in the scale model. The rows correspond to $n=50$ and $n=100$, the columns to the bottom-up and top-down algorithms, and the horizontal axis to the stopping parameter $\varepsilon$. The panels display the empirical means of Jaccard similarity, selected panel size, and $P(\text{false positive})$ over the Monte Carlo repetitions, for $\sigma_Y^2 \in \{1,0.9,0.8,0.7,0.6\}$.}
    \label{fig::EpsScaleHeatmaps}
\end{figure}

We finally examine the effect of the stopping parameter $\varepsilon$  on the performance of the algorithms in scale problems. To this end, for each sample size $n \in \{50,100\}$ and each value $\sigma_Y^2 \in \{1,0.9,0.8,0.7,0.6\}$, both algorithms are run over the grid of $\varepsilon$-values specified in Section \ref{sec::tech}. We summarize the results by means of the Jaccard similarity, the selected panel size, and $\Prob(\text{false positive})$ in Figure \ref{fig::EpsScaleHeatmaps}.

Figure \ref{fig::EpsScaleHeatmaps} shows that the dependence on $\varepsilon$ in the scale model is again substantial, but differs from that observed in the location setting. For the bottom-up procedure, the behaviour is relatively stable over a broad range of small and moderate values of $\varepsilon$. In particular, the Jaccard similarity changes only mildly across most of the grid, while the selected panel size remains rather large. Only for the largest values of $\varepsilon$ does one observe a noticeable contraction of the selected panels, accompanied in some cases by a modest reduction in $\Prob(\text{false positive})$.

The top-down procedure exhibits a different pattern. For small values of $\varepsilon$, its behaviour is comparatively stable, but once $\varepsilon$ reaches approximately $10^{-4}$, the selected panel size increases abruptly and, for both sample sizes, rapidly approaches the full feature set. This deterioration is accompanied by $\Prob(\text{false positive})$ close to one, while the Jaccard similarity does not improve accordingly. The $\varepsilon$-dependence of the top-down algorithm  in the scale model is concentrated around a rather sharp threshold, in contrast to the location model, where the deterioration depended more visibly on the signal strength $\Delta\mu$.

The scale results confirm the same general conclusion as in the location experiment: the stopping parameter $\varepsilon$ is problem-dependent and cannot be fixed in a universal manner. At the same time, the form of this dependence differs between the two simulation settings. In the location model, both algorithms respond visibly to changes in $\varepsilon$ over a comparatively wide range of values, whereas in the scale model the bottom-up procedure is more stable and the top-down procedure is dominated by an abrupt loss of performance once $\varepsilon$ becomes too large.

\subsection{Sensitivity of the objective functions in the location model}

\begin{figure}[htbp]
    \centering
    \includegraphics[width=0.9\textwidth]{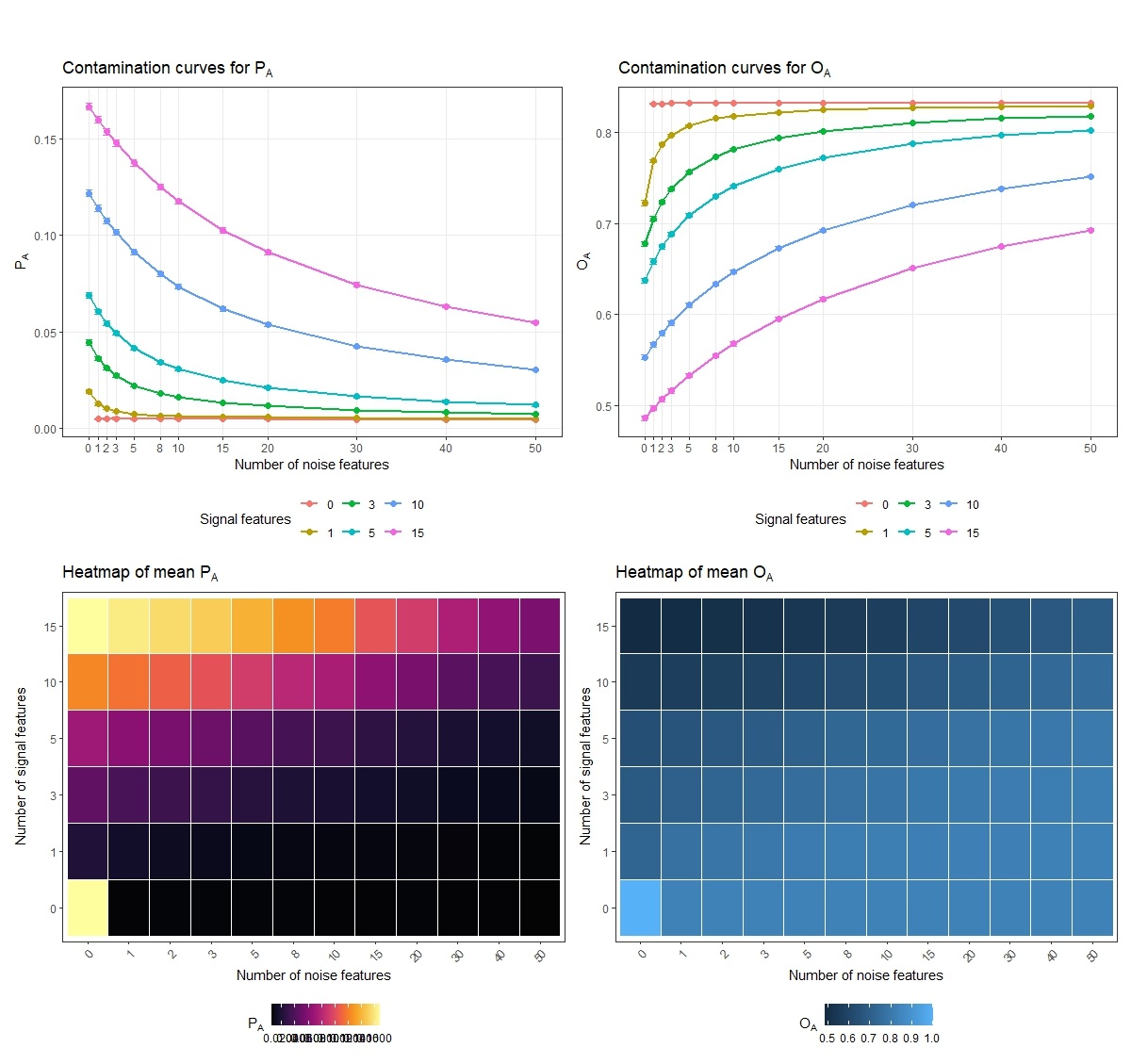}
    \caption{Behaviour of the estimated objective functions $\hat{\mathcal{P}}_\mathcal{A}$ and $\hat{\mathcal{O}}_{\mathcal{A}}$ in the location model under controlled mixtures of signal and noise, for $\Delta\mu = 1$. Candidate feature sets were constructed to contain prescribed numbers of truly shifted coordinates and irrelevant coordinates, and for each such composition the corresponding objective was evaluated over repeated Monte Carlo samples. The top row shows contamination curves as functions of the number of irrelevant coordinates for several fixed numbers of signal coordinates, while the bottom row shows the corresponding heatmaps over the full $(s, r)$-grid. The figure illustrates the sensitivity of the two criteria to progressive contamination of signal by null features in the location setting.}
    \label{fig:objective-sensitivity-location}
\end{figure}

\begin{figure}[htbp]
    \centering
    \includegraphics[width=0.9\textwidth]{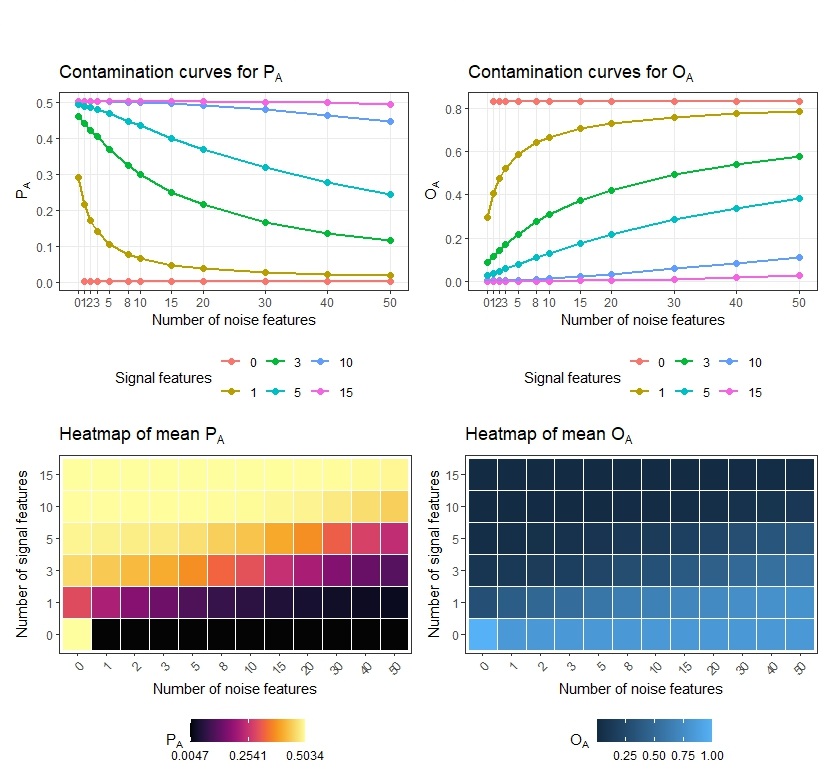}
    \caption{Sensitivity of $\widehat P_A$ and $\hat{\mathcal{O}}_{\mathcal{A}}$ in the location model for the stronger effect size $\Delta\mu = 3$. Compared with the previous figure, the same signal-noise mixtures are examined under a more pronounced location shift.}
    \label{fig:objective-sensitivity-location-delta3}
\end{figure}

To complement the previous location-model experiment, we additionally study the sensitivity of the objective functions themselves under controlled mixtures of signal and noise. For this purpose, we fix candidate feature sets containing prescribed numbers of truly shifted coordinates and irrelevant coordinates and, for each such composition, evaluate the normal-approximation estimators $\hat{\mathcal{P}}_\mathcal{A}$ and $\hat{\mathcal{O}}_{\mathcal{A}}$ over repeated Monte Carlo samples. The resulting line plots and heatmaps illustrate how the two criteria react to progressive contamination of signal by null features in the location example. In particular, this experiment shows whether the objectives respond sharply to the addition of irrelevant coordinates or instead remain comparatively flat over substantial parts of the $(s, r)$-grid, where $s$ is the number of included relevant features (signal) and $r$ the number of included irrelevant ones (noise). \\
For the moderate effect size $\Delta\mu = 1$ shown in Figure \ref{fig:objective-sensitivity-location}, both objectives still exhibit a reasonably structured response over the $(s, r)$-grid: increasing signal generally improves separation, while contamination by irrelevant coordinates remains visible in the corresponding curves and heatmaps. In contrast, for the stronger effect size $\Delta\mu = 3$ in Figure~\ref{fig:objective-sensitivity-location-delta3}, the behaviour of the two criteria becomes more distinct. While $\hat{\mathcal{O}}_{\mathcal{A}}$ continues to show a discernible dependence on the signal-noise composition, the objective $\hat{\mathcal{P}}_\mathcal{A}$ becomes much flatter over large parts of the grid and therefore less informative for distinguishing between feature sets with different amounts of contamination. This suggests that, under stronger location shifts, $\hat{\mathcal{P}}_\mathcal{A}$ tends to saturate, so that additional noise coordinates are penalized only weakly once a sufficiently strong signal is already present.

\end{document}